\documentclass[12pt]{article}
\usepackage[preprint]{tmlr}
\usepackage[utf8]{inputenc}
\usepackage[T1]{fontenc}
\usepackage{microtype}
\usepackage{graphicx}
\usepackage{amsmath, amssymb, amsthm}
\usepackage{geometry, array, booktabs}
\usepackage{tikz}
\usetikzlibrary{decorations.pathreplacing,calc}
\usepackage{natbib}
\usetikzlibrary{trees, positioning, arrows.meta, fit}

\newtheorem{theorem}{Theorem}[section]

\newtheorem{lemma}[theorem]{Lemma}
\newtheorem{corollary}[theorem]{Corollary}
\newtheorem{definition}[theorem]{Definition}
\newtheorem{proposition}[theorem]{Proposition}

\def\eg.{\mbox{e.}\mbox{g.}}
\def\ie.{\mbox{i.}\mbox{e.}}
\def\indic{{1\mkern-4mu\rm l}}
\def\Polya{{P\'{o}lya}}
\def\T{\mathcal{T}}
\def\x{\mathbf{x}}

\newenvironment{itemize*}{%
  \begin{list}{\textbullet}{%
       \setlength{\labelwidth}{1em}%
       \setlength{\topsep}{\parsep}%
       \setlength{\itemsep}{0pt}}%
    \vspace*{-\parskip}}{%
  \end{list}}

\title{{\Polya} Grammars}
\author{\name L\'eon Bottou \\
        \addr Flatiron Institute, New York \\[1ex]
        \name Yann Viegas \\
        \addr \'{E}cole Normale Sup\'erieure, Paris }
\date{}

\long\def\acks{%
L\'eon Bottou is a CIFAR fellow.
This work was carried out while Yann Viegas was a guest researcher at the Flatiron Institute.}

\begin{document}

\maketitle

\begin{abstract}
    A \textbf{{\Polya} grammar} is a stochastic process that generates strings in the language of a given context-free grammar (CFG) and can predict the output of any consistent probabilistic context-free grammar (PCFG). This construction is motivated by a desire to understand under which circumstances a learning system can recover compositional structures without supervision.

    This paper defines {\Polya} grammars and proves that they halt with probability one, that is, the probabilities of their finite outputs sum to one. The proof is technically complex because the self-reinforcing dynamics of the process can drive it into the critical regime or arbitrarily close to the singular regime. Further uses of {\Polya} grammars will be discussed at length in a forthcoming paper.
\end{abstract}

\section{Introduction}

A \textbf{{\Polya} grammar} is a stochastic process that generates strings in the language of a given context free grammar (CFG) and can predict any \emph{consistent} probabilistic context free grammar (PCFG)~\citep{booth-thompson-1973}.
The main focus of this contribution is the definition of the {\Polya} grammar in
section~\ref{SEC.definitions}, and the proof that it generates finite strings with
probability one (theorem~\ref{THM:halting}). Section~\ref{SEC:discussion} briefly
discusses the relevance of this result, and section~\ref{SEC:notations} collects the
notation used in the proof.

The difficulty is that the production probabilities of the {\Polya} grammar constantly evolve with the frequencies of the productions observed in the already completed parts of the derivation.
Long derivations drive them towards criticality, where
halting is fragile, and nothing a priori prevents some production probabilities from tending to zero. 
The proof has three parts.
\begin{itemize*}
  \item \emph{Static estimates.} Section~\ref{SEC:projected} recalls the PCFG that
        describes the parse trees conditioned on halting, and turns the forest identity
        into an identity that gives an explicit rate $O(c_\star^{-1/2})$ for the
        halting probabilities of the PCFG whose probabilities are frozen at the current
        counts, where $c_\star$ is the smallest production count.
        Section~\ref{SEC:tilted} tilts this construction by a cost that measures the
        size of a tree relative to the counts, and obtains the same rate for the
        probability of halting with a small cost.
  \item \emph{Closeness.} Section~\ref{SEC:closeness} compares the {\Polya} grammar with
        the tilted PCFG in relative entropy along the exploration of a subtree. An
        exploration therefore completes with a bounded cost with a fixed probability,
        and fails with probability $O(c_\star^{-1/2})$ (theorem~\ref{THM:subtree}).
  \item \emph{Halting.} Section~\ref{SEC:reduction} reduces the problem to irreducible
        grammars. Section~\ref{SEC:endgame} shows that, on a trajectory that does not
        halt, all production counts grow linearly, by measuring time in units relative
        to the counts and by controlling the delays between the selection of a
        production and its completion (theorem~\ref{THM:linear-growth}). L\'evy's
        zero-one law then concludes: a trajectory that does not halt would need a number
        of pending leaves growing faster than $\sqrt t$, whereas this number is of order
        $\sqrt t$ on average.
\end{itemize*}
Section~\ref{SEC:numerics} illustrates these mechanisms on two small grammars, and
section~\ref{SEC:ai} details the use of AI for this work. A brief appendix reshapes
the argument to {\Polya} urns with delayed credits.

\section{Definitions}
\label{SEC.definitions}

\subsection{Context Free Grammars (CFG)}

Let $G = (V, \Sigma, R, s)$ be a \textbf{context-free grammar}, where $\Sigma$ is a set of terminal symbols, $V$ is a finite set of non-terminal symbols, $s\in{V}$ is the start symbol, and $R$ the set of productions, partitioned into subsets $R_u$, each containing $r_u$ productions $u\rightarrow\alpha$ that describe how non-terminal $u\in V$ can be rewritten as a string $\alpha$ of terminals or non-terminals. Slightly departing from the standard notation, we use lowercase letters $s$, $u$, $v$ for non-terminal symbols because they also play the role of types in branching processes.

A grammar describes how to construct \textbf{parse trees} whose nodes are associated to a terminal or non-terminal symbol called \textbf{types}. Nodes are classified as either terminal or non-terminal nodes depending on their type. The simplest parse tree only contains a root node of type $s$. Any non-terminal leaf of a parse tree can be expanded by selecting a production $u\rightarrow \alpha$ for its non-terminal symbol and creating children nodes for each symbol in string $\alpha$. 
We say that a parse-tree node is complete when its descendant leaves are all terminal. We say that the parse tree is \textbf{complete} when the root node is complete.  

We strictly require that $G$ has \textbf{no useless non-terminals}: every non-terminal $v \in V$ is reachable from the start symbol $s$ and can be derived into at least one finite string of terminal symbols only \citep{hopcroft-2001}. 
The \textbf{language} represented by a grammar is the set of all finite strings of terminals that it can produce.

\subsection{Probabilistic Context Free Grammars (PCFG)}

Consider a stochastic process whose states are parse trees $\T_t$, with $\T_0$ containing only a root node of type $s$. The process halts when $\T_t$ is a complete parse tree, in which case we define $\T_{t+1}=\T_t$. 
Otherwise, we form $\T_{t+1}$ by expanding the leftmost non-terminal leaf of $\T_t$ using a random production selected according to predefined probabilities $p_{ui}$ satisfying
$$ \forall u\in V \quad \sum_{i \in R_u} p_{ui} = 1.$$ 
    
The probability of generating a certain parse tree is the product of the probabilities of the selected productions.
The probability that a PCFG generates a string in its language is the sum of the probabilities of all complete parse trees whose leaves match the string. A PCFG that almost surely halts in finite time is called \textbf{consistent} because the string generation probabilities sum to one. A consistent PCFG therefore represents a valid probability distribution over the language of its grammar~\citep{booth-thompson-1973}.

Since the probability of generating a complete parse tree does not depend on the order in which leaves were expanded, we can construct the same complete trees with the same probabilities with rounds of simultaneously expanding all the non-terminal leaves of a tree at once. Let the coefficients of row vector $\mathbf{z}_d$ count the number of leaves of each type $u\in V$ after $d$ such rounds. Random vector $\mathbf{z}_d$ follows a \textbf{Galton--Watson branching process} with multiple types~\citep{booth-thompson-1973,harris-1964}.

Let $A_{vui}$ be the number of occurrences of non-terminal $v \in V$ in the production $i\in R_u$ and form matrix $\mathbf{B}$ with coefficients $B_{uv} = \sum_{i\in R_u} p_{ui}\, A_{vui}$. The relation $\mathbb{E}[\mathbf{z}_{d+1}|\mathbf{z}_d]=\mathbf{z}_d\mathbf{B}$ reveals the role of the spectral radius $\varrho(\mathbf{B})$. 
Intuitively a subcritical process ($\varrho<1$) almost surely halts, and a critical process ($\varrho=1$) also halts if random fluctuations are sufficient to eventually kill the process (which then remains dead).

\textbf{Sevastyanov's theorem} \citep{sevastyanov-1951,jirina-1970}
precisely states that such a process halts in finite time with probability 1 if and only if $\varrho(\mathbf{B})\leq 1$, except for \textbf{singular}\footnote{This is our terminology. Sets of types that can form a never-ending Markov chain are called ``final classes'' by \citet[Thm.~10.1]{harris-1964} and ``final index sets'' by~\citet{jirina-1970}.} cases in which $\textbf z_d$ turns into a never-ending Markov process (hence $\varrho=1$). Such singular cases cannot occur when $p_{ui}>0$ because there always is a possible complete parse tree (no useless non-terminals) and its probability is strictly positive.

\begin{figure}[t]
\centering
\begin{tikzpicture}[
  level distance=1.5cm,
  level 1/.style={sibling distance=6.5cm},
  level 2/.style={sibling distance=2.8cm},
  level 3/.style={sibling distance=1.1cm},
  every node/.style={circle, draw, minimum size=0.7cm, inner sep=1pt, font=\sffamily\footnotesize},
  spine/.style={very thick, draw=blue!80, fill=blue!10},
  completedroot/.style={thick, draw=black, fill=gray!40},
  completednode/.style={draw=black, fill=gray!15},
  terminal/.style={rectangle, rounded corners, draw=green!60!black, fill=green!20},
  frontier/.style={thick, dashed, draw=red!80, fill=red!10},
  edge from parent/.style={draw, thick}
]

% Top-down tree definition
\node[spine, label=right:{\color{blue}Root}] {$s$}
  child { node[completedroot] (u1) {$u_1$}
    child { node[terminal] (a1) {$a_1$} }
    child { node[terminal] {$a_2$} }
  }
  child { node[spine] (v1) {$v_1$}
    child { node[completedroot] {$u_3$}
      child { node[completednode] {$u_2$}
         child { node[terminal] (a3) {$a_3$} }
      }
      child { node[terminal] (a4) {$a_4$} }
    }
    child { node[spine] (v2) {$v_2$}
      child { node[terminal] {$a_5$} }
      child { node[frontier] {$v_3$} }
      child { node[terminal] {$a_6$} }
    }
    child { node[frontier] {$v_4$} }
  };

\node[draw=red, very thick, dashed, rectangle, rounded corners = 1cm, inner sep=5pt, fit=(u1) (a1) (a3) (a4), label={[anchor=center, shift={(-1cm,-4cm)}]{\color{red}Complete Forest $F_t$}}] {};

% Legend Box
\begin{scope}[shift={(5.5, -2.8)}]
  \node[completedroot, minimum size=0.5cm] at (0.5, -1.6) {}; 
  \node[draw=none, rectangle, right] at (1, -1.6) {Complete Roots};

  \node[completednode, minimum size=0.5cm] at (0.5, -2.4) {}; 
  \node[draw=none, rectangle, right] at (1, -2.4) {Complete Internal Nodes};

  \node[terminal, minimum size=0.5cm] at (0.5, -3.2) {}; 
  \node[draw=none, rectangle, right] at (1, -3.2) {Terminal Leaves};

  \node[frontier, minimum size=0.5cm] at (0.5, -4.0) {}; 
  \node[draw=none, rectangle, right] at (1, -4.0) {Non-terminal leaves};
\end{scope}

\end{tikzpicture}
\caption{Structure of the {\Polya} grammar parse tree $\T_t$ and complete forest $F_t$.}
\end{figure}
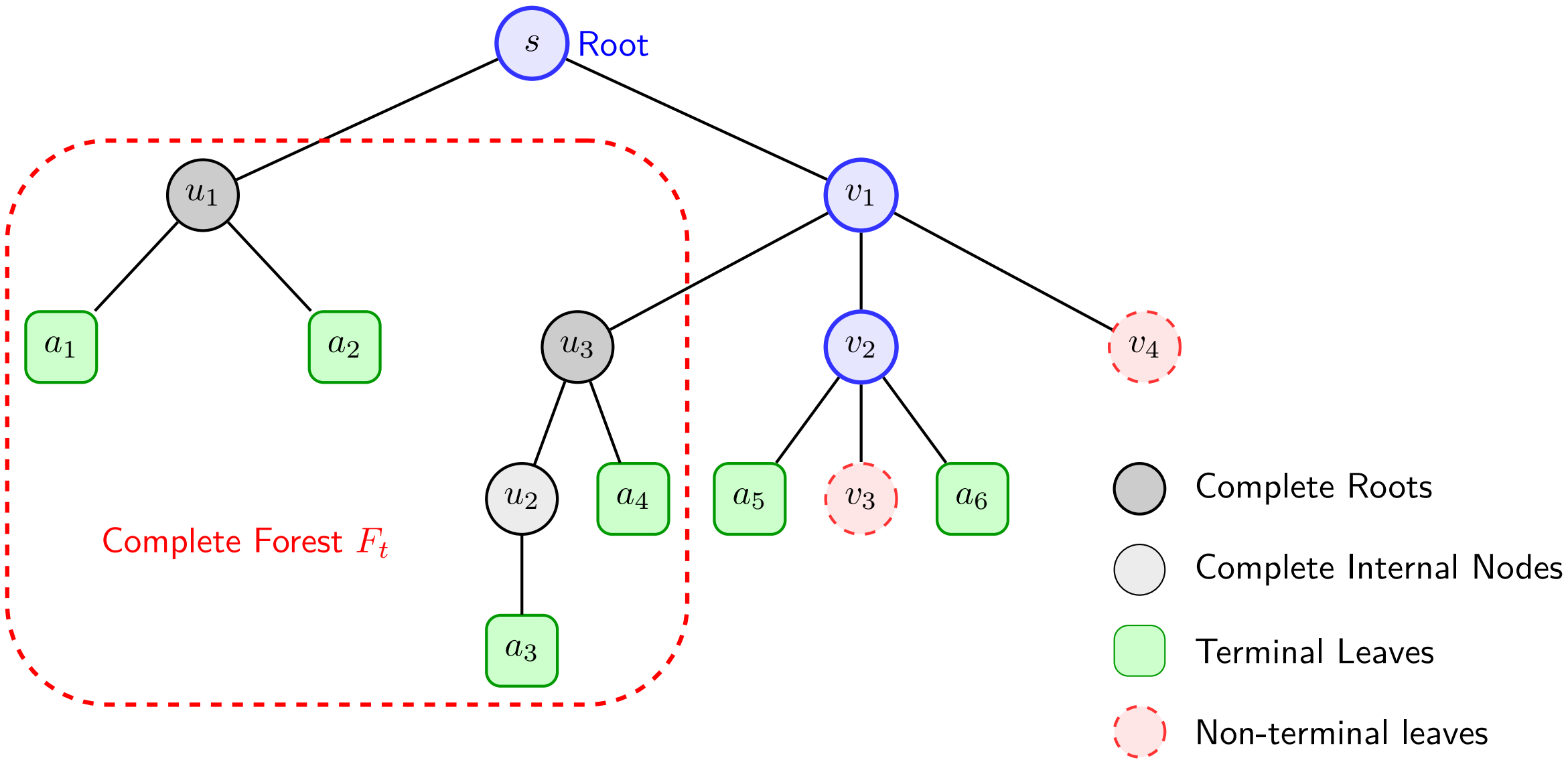

\subsection{{\Polya} Grammars}

We are however interested in a different process, one that adapts probabilities on the fly. The state of the process at each time step is represented by a parse tree $\T_t$, with $\T_0$ containing only an $s$-labeled root node.
\begin{itemize*}
    \item Let $F_t$ be the \textbf{complete forest} featuring all complete nodes in $\T_t$. 
    \item Let $c_{ui}(t)$ count how many nodes of type $u$ in $F_t$ have been previously expanded using production $i\in R_u$. 
    \item Let $c_u(t)$ count the number of nodes of type $u$ in $F_t$. Since all nodes in $F_t$ are complete, $c_u(t) = \sum_{j \in R_u} c_{uj}(t)$. 
    \item Let $c(t)=\sum_u c_u(t)$ count the total number of nodes in $F_t$.
\end{itemize*}

The process halts when $\T_t$ is a complete parse tree, that is $\T_t=F_t$.
When this is the case, we define $\T_{t+1}=\T_t$. 
Otherwise, we form $\T_{t+1}$ by expanding the leftmost non-terminal leaf of $\T_t$ using a random production selected with probability:
\[
   p_{ui}(t) = \frac{c_{ui}(t)+\alpha_{ui}}{c_u(t)+\sum_j\alpha_{uj}}
   \qquad\text{for some Laplace smoothing coefficients $\alpha_{ui}>0$.}
\]

\subsection{Consistency}

Crucially, the counters $c_{ui}(t)$ do not update when this random decision is made. They only update when and if the node joins the complete forest~$F_t$. Since probabilities $p_{ui}(t)$ favor the productions that appear in complete sub-trees, the process self-organizes towards criticality. 
Without this delay, the counters have substantial chances
of entering the non-consistent PCFG domain and cause
the process to run away.

This makes the halting of the {\Polya} grammar a non-trivial question. As the
probabilities approach criticality, some of them could also tend to zero, so that the
process would approach one of the singular cases of Sevastyanov's theorem. 

The focus of this contribution is the following result:

\medskip
\begin{theorem}
\label{THM:halting}
The {\Polya} grammar process halts with probability 1 in finite time.
\end{theorem}

% ==============================

\section{Discussion}
\label{SEC:discussion}

This particular result is a technical component in a broader argument about the unsupervised discovery of latent structures. Although this broader argument is the topic of a paper in preparation, it seems necessary here to explain enough to justify this construction. 

\subsection{Context}

Machine learning offers a variety of principled algorithms to infer the values or the conditional distribution of latent variables that are not observed but whose role is posited~\citep{rabiner-1989,bishop-2007,blei-2003}. In contrast, discovering the shape of latent structures from observed data has proven far more difficult. Even when enforcing sensible sparsity constraints, the structure that best explains the data rarely yields interpretable or useful results.

This is well illustrated by the challenges of unsupervised grammar induction. In one of the earliest papers on the subject, \citet{carroll-charniak-1992} use a dependency grammar to construct a synthetic text corpus. Searching the grammars that best fit the corpus yields \emph{``bizarre''} grammars with \emph{``large numbers of long rules''} compared to the correct one. They eventually obtain better results by guiding their algorithm towards the correct solution using uncomfortably specific constraints.\footnote{They blame local minima but evidence points to a deeper problem~\citep[footnote~5]{kim-2019}.}
What is the point of grammar induction if one has to hardcode the shape of the solution into the system?
Further research on unsupervised grammar induction~\citep{manning-2010,cohen-2008,cohen-smith-2009,eisner-2013} failed to address this question. 

The situation today is very different. Large language models can undeniably acquire latent structures that model far more than syntax. Nothing in their architecture resembles the ad-hoc constraints that seemed unavoidable a couple years earlier. Many authors invoke scale without explaining why scale should make the problem disappear.  There is evidence that certain neural architectures can recover compositional structures from small-scale synthetic data~\citep{lake-baroni-2018,lake-baroni-2023} and that neural parametrization helps grammar induction in general~\citep{kim-2019}.
Understanding precisely how these systems solve the unsupervised grammar induction problem can tell us a lot about how modern AI systems actually work. 

\subsection{Prediction}

Both consistent PCFGs and {\Polya} grammars are generative processes that halt with probability 1 after producing a single finite string in the language of their grammar. We can turn them into processes that generate infinite sequences of $\diamond$-separated strings by topping their grammar with a special root $s^*$ with a single production $s^*\rightarrow s \diamond s^*$.
Such extended processes induce probability measures over the set of infinite sequences $(\x_1,\x_2,\dots)$ of finite strings of terminals.
For the {\Polya} grammar, this requires each derivation of $s$ to halt. After $n$ strings, the next derivation is a {\Polya} grammar whose smoothing coefficients are the loaded counts accumulated so far. Theorem~\ref{THM:halting}, which holds for every choice of smoothing coefficients, therefore ensures that each $\x_n$ is finite with probability one. 
Let $\mu$ be the measure associated with a particular consistent PCFG and let $\rho$ be the measure associated with a {\Polya} grammar. 

Let $\x_{1..n}$ represent a sequence of $\diamond$-separated strings generated by a particular PCFG.
Assume for simplicity that the underlying grammar is non-ambiguous so that we can recover the unique parse tree associated with each string and count its productions.
Informally, $\rho(\cdot|\x_{1..n})$ approaches $\mu(\cdot|\x_{1..n})$ when $n\rightarrow\infty$ because the same observed production counts provide estimates for the PCFG parameters $p_{ui}^{\mu}$, and also seed the production probabilities $p_{ui}(t)$ used for further steps of the {\Polya} grammar. More generally, under suitable conditions, for instance when grammar $G'$ is non-ambiguous, a {\Polya} grammar on $G'$ \textbf{predicts} any PCFG on a sub-grammar $G$ of $G'$.
This phenomenon is akin to in-context learning in large language models.

\subsection{Grammar recovery}

Suppose now that we have a training set composed of a number of sequences~$\x_{1..n_i}^{(i)}$ that we assume were generated by different PCFGs $\mu_{G}^{(i)}$ associated with a same unknown grammar~$G$ but different production probabilities~$\mathbf{p}^{(i)}$. We can then seek a grammar $G'$ that makes the {\Polya} grammar $\rho_{G'}$ predict all the $\mu^{(i)}_{G}$ as quickly as possible.  The language of $G'$ must of course contain the language of $G$ so that prediction is possible in the first place. We can then quantify the prediction speed, for instance by determining how quickly 
\[
    \mathcal{C}_n(\rho_{G'}, \mu^{(i)}_{G}) 
    = \frac{1}{n} \sum_{t=0}^{n-1} ~ \mathbb{E}_{\x_{1..t}\sim\mu^{(i)}_{G}} \left[ ~ 
            \log\frac{\mu^{(i)}_{G}(\x_{t+1}|\x_{1..t})}{\rho_{G'}(\x_{t+1}|\x_{1..t})} ~ \right]
        ~~\stackrel{n\rightarrow\infty}{\longrightarrow}~~ 0.
\]
We can then contrast two cases:
\begin{itemize}
    \item 
    When the Laplace smoothing coefficients $\alpha_{ui}$ are all equal to $1$, an analysis (in preparation) shows that this convergence speed essentially depends on the number of active productions in $G'$ and, to a lesser extent, on average properties of the parse trees generated by $\mu^{(i)}_{G}$. 
    Therefore such a criterion tends to select the most compact grammar $G'$ whose language covers all the examples. 
    This favors highly compositional grammars whose language can be far larger than the training set suggests. 
    We can then condition a {\Polya} grammar with a prompt that differs substantially from the training data and observe generations that recombine structural components of the training sequences in rich ways. 

    \item
    Things are very different if one searches both the grammars $G'$ and the best Laplace smoothing coefficients $\alpha_{ui}$ because $\mathcal{C}_n(\rho_{G'},\mu^{(i)}_{G})$ can also be written as
    \[  
       \mathcal{C}_n(\rho_{G'},\mu^{(i)}_{G}) ~=~ \frac1n\,\mathbb{E}_{\x_{1..n}\sim\mu^{(i)}_{G}} \left[ ~
            \log\frac{\mu^{(i)}_{G}(\x_{1..n})}{\rho_{G'}(\x_{1..n})}  ~\right] 
              ~=~ \frac1n\,\mathrm{KL}\big(\mu^{(i)}_{G}|_{n} \,\big\|\, \rho_{G'}|_{n}\big) ~.
    \]
    Our criterion now tends to select grammars $G'$ that quickly split into separate branches with large Laplace smoothing coefficients~$\alpha_{ui}$ that separately model the statistics of each training sequence and, for all practical purposes, freeze the {\Polya} grammar production probabilities $p_{ui}(t)$ to nearly constant values. Such solutions reproduce the bizarre grammars of~\citet{carroll-charniak-1992}.   
\end{itemize}
In conclusion, {\Polya} grammars clarify the contrast between finding bizarre grammars that closely fit the training sequences, and finding highly compositional grammars that make in-context learning work for many more sequences.

% ==============================

\section{Notations}
\label{SEC:notations}

This section collects the notation used in the rest of the paper. Throughout, the
grammar $G=(V,\Sigma,R,s)$ has no useless non-terminals.

\paragraph{Productions.}
A production $u\to\alpha$ of $R_u$ is written $(u,i)$ with $i\in R_u$. We write
$r_u=|R_u|$, $|R|=\sum_ur_u$ for the number of productions, and
$r_{\max}=\max_ur_u$. Recall that $A_{vui}$ is the number of occurrences of the
non-terminal $v$ in the right-hand side of production $(u,i)$. Its number of
non-terminal children is $m_{ui}=\sum_vA_{vui}$, and we write
$m_{\max}=\max_{u,i}m_{ui}$ and $k_{\max}=\max(1,m_{\max})$. A production is
\textbf{terminating} when $m_{ui}=0$.

\paragraph{Start types.}
The letter $s$ denotes the start symbol of the grammar, but we also use it for the
root type of any derivation. An \textbf{ordered forest of start types} is a finite
sequence $\boldsymbol\sigma=(s_1,\dots,s_k)$ of non-terminals, for instance a single
root, or the non-terminal children of a production, in their order of appearance.

\paragraph{Parse trees.}
Recall that a parse tree is complete when all its leaves are terminal. For each
$s\in V$, let $\mathcal C_s$ be the countable set of complete parse trees whose root has
type $s$. For a complete tree $T$, we write $x\in T$ to say that $x$ is a non-terminal
node of $T$, and $r(x)$ for the production used to expand $x$. We write $N_{ui}(T)$ for
the number of nodes of $T$ expanded with production $(u,i)$, $N_u(T)=\sum_{i\in R_u}N_{ui}(T)$,
and $|T|=\sum_{u,i}N_{ui}(T)$ for the number of non-terminal nodes of $T$. The same
notation applies to forests.

Since the grammar has no useless non-terminals, $\mathcal C_s$ is not empty. For each
$s\in V$, we fix a tree $T_s\in\mathcal C_s$ with the smallest number of non-terminal
nodes, and we let $s_G=\max_s|T_s|$. This constant only depends on the grammar.

\paragraph{Count vectors.}
A count vector $\mathbf x=(x_{ui})$ is a non-negative vector indexed by the
productions. We write $x_u=\sum_{i\in R_u}x_{ui}$ and, when $x_u>0$ for all $u$,
$\mathbf p(\mathbf x)$ for the production probabilities
\[
   p_{ui}(\mathbf x)~=~\frac{x_{ui}}{x_u}~.
\]
The smoothing coefficients form a count vector $\boldsymbol\alpha>0$. We write
$\|\boldsymbol\alpha\|_1=\sum_{u,i}\alpha_{ui}$ and $\alpha_{\min}=\min_{u,i}\alpha_{ui}$.

\paragraph{Forests and loaded counts.}
For a finite forest $F$ of complete parse trees, $c_{ui}$ counts its nodes expanded
with production $(u,i)$, $c_v=\sum_{i\in R_v}c_{vi}$ counts its nodes of type $v$, and
$h_v$ counts its trees whose root has type $v$. The \textbf{loaded counts} are
$\mathbf d=\mathbf c+\boldsymbol\alpha$, and we write
$c_\star=\min_{u,i}c_{ui}$ for the smallest production count. For the {\Polya}
grammar, $\mathbf c(t)$ and $\mathbf h(t)$ are the counts of the complete forest $F_t$,
$\mathbf d(t)=\mathbf c(t)+\boldsymbol\alpha$, and the selection probabilities of
section~\ref{SEC.definitions} are $p_{ui}(t)=p_{ui}\big(\mathbf d(t)\big)$.
Sections~\ref{SEC:projected} and~\ref{SEC:tilted} apply to any finite complete forest,
in particular to $F_t$ at any time $t$. 

\paragraph{PCFG laws.}
For production probabilities $\mathbf p$ and a complete tree $T$,
\[
   P_{\mathbf p}(T)~=~\prod_{u,i}p_{ui}^{N_{ui}(T)}
\]
is the probability that the PCFG with probabilities $\mathbf p$, started from a node
whose type is the root type of $T$, generates $T$. When the derivation starts from an
ordered forest of start types $\boldsymbol\sigma$, we write $P_{\mathbf p}^{\boldsymbol\sigma}$
for its law and $\mathbb E_{\mathbf p}^{\boldsymbol\sigma}$ for the corresponding
expectation, and we drop the superscript when the start type is clear from the context.

\paragraph{Relative entropy.}
For probability distributions $Q$ and $P$ on a countable set,
\[
   \mathrm{KL}(Q\|P)~=~\sum_\omega Q(\omega)\log\frac{Q(\omega)}{P(\omega)}~,
\]
with the conventions $0\log(0/P)=0$ and $Q\log(Q/0)=+\infty$ when $Q>0$. It is
non-negative, and zero only when $Q=P$. The same definition applies to probability
vectors over the productions of a type.

\paragraph{Constants.}
The letters $K_G$, $K_1$, $K_2,\dots$ denote constants that only depend on the grammar
and on the smoothing coefficients $\boldsymbol\alpha$.

% ==============================
% The proof

% ============================================================
\section{Projected PCFG}
\label{SEC:projected}
% ============================================================

This section only concerns PCFGs with fixed production probabilities.
It recalls the classical construction of the PCFG that describes the parse trees
conditioned on halting \citep{chi-1999,smith-johnson-2007}, and shows that, 
when the production probabilities are estimated from the counts of a complete forest, 
the halting probabilities admit an
explicit rate that requires neither spectral arguments nor positivity bounds.

\subsection{Halting probabilities}

Let $\mathbf p=(p_{ui})$ be production probabilities, that is, $p_{ui}\ge0$ and
$\sum_{i\in R_u}p_{ui}=1$ for all $u\in V$. For each start type $s\in V$, let
$\mathcal C_s$ be the countable set of complete parse trees whose root has type $s$.
For $T\in\mathcal C_s$, we write $N_{ui}(T)$ for the number of nodes of $T$ expanded
with production $(u,i)$, $|T|=\sum_{u,i}N_{ui}(T)$ for its number of non-terminal
nodes, and
\[
   P_{\mathbf p}(T)=\prod_{u,i}p_{ui}^{N_{ui}(T)}
\]
for the probability that the PCFG started from a node of type $s$ generates $T$.
The \textbf{halting probability} of type $s$ is
\[
   \rho_s(\mathbf p)=\sum_{T\in\mathcal C_s}P_{\mathbf p}(T)~.
\]
Splitting a complete tree at its root, a tree of $\mathcal C_s$ is a production
$(s,i)$ followed by a tuple of complete trees, one for each non-terminal child. Summing
the products of their probabilities gives
\begin{equation}
  \label{EQ:halting-fixed-point}
  \rho_s(\mathbf p)~=~\sum_{i\in R_s}p_{si}\prod_{v\in V}\rho_v(\mathbf p)^{A_{vsi}}~.
\end{equation}
When $\mathbf p>0$, each $\rho_s(\mathbf p)$ is positive because the grammar has no
useless non-terminals, so that $\mathcal C_s$ contains at least one tree, and its
probability is positive.

\subsection{Projected PCFG}

Assume $\rho_u(\mathbf p)>0$ for all $u\in V$. We abbreviate $\rho_u=\rho_u(\mathbf p)$
and define
\begin{equation}
   \label{EQ:projected-probas}
   \xi_{ui}=\frac{\prod_v\rho_v^{A_{vui}}}{\rho_u}~,
   \qquad
   \overline p_{ui}=p_{ui}\,\xi_{ui}~.
\end{equation}
By~\eqref{EQ:halting-fixed-point}, $\sum_{i\in R_u}\overline p_{ui}=1$, so that
$\overline{\mathbf p}$ is a valid set of production probabilities.

\medskip

\begin{definition}[Projected PCFG]
The PCFG with production probabilities $\overline{\mathbf p}$ 
defined in~\eqref{EQ:projected-probas} is called the
\textbf{projected PCFG}.
\end{definition}

\medskip

\begin{lemma}[Projection]
\label{LEM:projection}
For every start type $s\in V$ and every complete tree $T\in\mathcal C_s$,
\begin{equation}
  \label{EQ:projection}
  P_{\overline{\mathbf p}}(T)~=~\frac{P_{\mathbf p}(T)}{\rho_s}
  \qquad\text{that is}\qquad
  \rho_s~=~\prod_{x\in T}\xi_{r(x)}^{-1}~,
\end{equation}
where $x$ ranges over the non-terminal nodes of $T$ and $r(x)$ denotes the production
used to expand $x$. Consequently the projected PCFG halts with probability one from
every type, and its distribution over complete trees is the conditional distribution
$P_{\mathbf p}(\,\cdot\,|\,\text{halting})$ of the original PCFG.
\end{lemma}
\begin{proof}
By definition $P_{\overline{\mathbf p}}(T)=P_{\mathbf p}(T)\prod_{x\in T}\xi_{r(x)}$.
In the product of the ratios $\xi_{r(x)}$, the factor $\rho_v$ of each non-root
non-terminal node of type $v$ appears once in the numerator of the ratio of its parent
and once in the denominator of its own ratio. Only the denominator $\rho_s$ of the root
remains, which proves~\eqref{EQ:projection}. Summing~\eqref{EQ:projection} over
$T\in\mathcal C_s$ gives
$\rho_s(\overline{\mathbf p})=\rho_s(\mathbf p)/\rho_s(\mathbf p)=1$.
\end{proof}

\emph{Remark.}~
The projected PCFG differs from the original PCFG only when the latter fails to halt
with probability one. When $\rho_u=1$ for all $u$, all ratios $\xi_{ui}$ are equal to
one and $\overline{\mathbf p}=\mathbf p$. In particular the projection of a critical
PCFG is the same critical PCFG.

\subsection{The projection identity}

We now consider production probabilities estimated from the counts of a complete
forest, possibly smoothed.

\medskip
\begin{lemma}[Forest identity]
\label{LEM:forest-identity}
Let $F$ be a finite forest of complete parse trees, let $c_{ui}$ count its nodes
expanded with production $(u,i)$, let $c_v=\sum_{i\in R_v}c_{vi}$, and let $h_v$ count
its trees whose root has type $v$. Then, for every $v\in V$,
\[
   c_v~=~h_v+\sum_{u\in V}\sum_{i\in R_u}c_{ui}\,A_{vui}~.
\]
\end{lemma}
\begin{proof}
Every non-terminal node of a complete tree is expanded. Every node of type $v$ in $F$
is either the root of one of its trees or the child of an expanded node of $F$. Counting
the latter according to the production used to expand their parent gives the identity.
\end{proof}

Throughout the rest of this section, $F$ is a finite forest of complete parse trees,
$\mathbf c=(c_{ui})$ and $\mathbf h=(h_v)$ are its production and root counts as in
lemma~\ref{LEM:forest-identity}, $\boldsymbol\alpha=(\alpha_{ui})>0$ are smoothing coefficients,
$\|\boldsymbol\alpha\|_1=\sum_{u,i}\alpha_{ui}$, and the production probabilities are
\[
   p_{ui}=\frac{d_{ui}}{d_u}
   \qquad\text{with}\qquad
   d_{ui}=c_{ui}+\alpha_{ui}~,\quad d_u=\sum_{i\in R_u}d_{ui}~.
\]
Since $\mathbf p>0$, the halting probabilities $\rho_u$ are positive.
Define $V_u=-\log\rho_u\ge0$ and let $f(z)=z-1-\log z\ \ge\ 0$ for $z>0$.

\medskip
\begin{theorem}[Projection identity]
\label{THM:projection-identity}
With the notations above,
\begin{equation}
  \label{EQ:projection-identity}
  \sum_{u,i}c_{ui}\,f(\xi_{ui})
  ~+~\sum_{v}h_v\,V_v
  ~+~\sum_{u,i}\alpha_{ui}\,\xi_{ui}
  ~=~\|\boldsymbol\alpha\|_1~.
\end{equation}
\end{theorem}
\begin{proof}
Since $\sum_{i\in R_u}p_{ui}\,\xi_{ui}=1$ and $p_{ui}=d_{ui}/d_u$, we have
\[
   \sum_{i\in R_u}d_{ui}\,\xi_{ui}=d_u=\sum_{i\in R_u}d_{ui}
\]
for all $u$, and therefore
\begin{equation}
  \label{EQ:proof-normalization}
  \sum_{u,i}d_{ui}\,(\xi_{ui}-1)~=~0~.
\end{equation}
On the other hand, $\log\xi_{ui}=V_u-\sum_vA_{vui}V_v$. Using
lemma~\ref{LEM:forest-identity},
\begin{equation}
  \label{EQ:proof-log}
  \sum_{u,i}c_{ui}\log\xi_{ui}
  ~=~\sum_u c_u\,V_u-\sum_vV_v\sum_{u,i}c_{ui}\,A_{vui}
  ~=~\sum_vh_v\,V_v~.
\end{equation}
Subtracting~\eqref{EQ:proof-log} from~\eqref{EQ:proof-normalization} and substituting
$d_{ui}=c_{ui}+\alpha_{ui}$ gives
\[ 
  \sum_{u,i}c_{ui}f(\xi_{ui})+\sum_{u,i}\alpha_{ui}(\xi_{ui}-1)=-\sum_vh_vV_v~.\qedhere
\] 
\end{proof}

Since all terms in the left-hand side of~\eqref{EQ:projection-identity} are non-negative,
\begin{equation}
  \label{EQ:projection-bounds}
  f(\xi_{ui})\le\frac{\|\boldsymbol\alpha\|_1}{c_{ui}}~,\qquad
  \xi_{ui}\le\frac{\|\boldsymbol\alpha\|_1}{\alpha_{ui}}~,\qquad
  \prod_v\rho_v^{\,h_v}\ge e^{-\|\boldsymbol\alpha\|_1}~.
\end{equation}
The last inequality has a simple interpretation. Start the PCFG with probabilities
$\mathbf p$ from $h_v$ independent nodes of type $v$ for each $v\in V$, that is, one 
for each root of $F$ with the same type. The probability that all these
derivations halt is $\prod_v\rho_v^{\,h_v}$, which remains at least
$e^{-\|\boldsymbol\alpha\|_1}$ however large the forest $F$ is.

\medskip
In particular, this result without smoothing gives a short proof of the consistency of
maximum likelihood estimates \citep{chi-geman-1998}, without any spectral argument and
without having to exclude the singular cases of Sevastyanov's theorem.

\medskip
\begin{corollary}[Empirical PCFG]
\label{COR:empirical}
Let $\widetilde V$ be the set of types that appear in $F$, and let
$\widetilde p_{ui}=c_{ui}/c_u$ for $u\in\widetilde V$. The PCFG with probabilities
$\widetilde{\mathbf p}$ halts with probability one from every type of $\widetilde V$.
\end{corollary}
\begin{proof}
The productions with $\widetilde p_{ui}>0$ are those with $c_{ui}>0$, and their
non-terminal children have types in $\widetilde V$. Hence the PCFG with probabilities
$\widetilde{\mathbf p}$, started from a type of $\widetilde V$, only produces types of
$\widetilde V$. Each $u\in\widetilde V$ labels a node of $F$, whose subtree is a complete
tree generated with positive probability, so that $\widetilde\rho_u>0$. Defining
$\xi_{ui}$ as above for the productions with $c_{ui}>0$, the proof of
theorem~\ref{THM:projection-identity} with $\boldsymbol\alpha=0$ gives
$\sum_{u,i}c_{ui}f(\xi_{ui})+\sum_vh_vV_v=0$. Therefore $\xi_{ui}=1$ whenever
$c_{ui}>0$. Applying~\eqref{EQ:projection} to the subtree of a node of type $u$ in $F$,
which only uses such productions, gives $\widetilde\rho_u=1$.
\end{proof}

\subsection{A rate for the halting probabilities}

The first bound of~\eqref{EQ:projection-bounds} shows that $\xi_{ui}\to1$ when
$c_{ui}\to\infty$. The tree identity~\eqref{EQ:projection} then turns this into a rate
for the halting probabilities. We use the following elementary inequality.

\medskip
\begin{lemma}
\label{LEM:f-inverse}
For all $z>0$, $\displaystyle f(z)\ge\frac{(\log z)^2}{2\,(1+|\log z|)}$.

Consequently, $f(z)\le\epsilon$ implies $|\log z|\le\epsilon+\sqrt{\epsilon^2+2\epsilon}
\le2\epsilon+\sqrt{2\epsilon}$.
\end{lemma}
\begin{proof}
Write $s=\log z$ and $g(s)=f(e^s)=e^s-1-s$. For $s\ge0$, $g(s)\ge s^2/2$. For $s\le0$,
the function $\phi(s)=2(1-s)\,g(s)-s^2$ satisfies $\phi(0)=0$ and
$\phi'(s)=2s\,(1-e^s)\le0$, hence $\phi(s)\ge0$. In both cases
$g(s)\ge s^2/(2(1+|s|))$. If $f(z)\le\epsilon$, then $y=|\log z|$ satisfies
$y^2\le2\epsilon(1+y)$, which gives the second statement.
\end{proof}

For each start type $s\in V$, fix a complete tree $T_s\in\mathcal C_s$ with the smallest
number of non-terminal nodes, and let $s_G=\max_s|T_s|$. This constant only depends on the
grammar. Let $c_\star=\min_{u,i}c_{ui}$ be the smallest production count.

\medskip
\begin{theorem}[Halting rate]
\label{THM:halting-rate}
If $c_\star>0$, then, for every start type $s\in V$,
\[
   1-\rho_s~\le~V_s~\le~
   s_G\left(\sqrt{\frac{2\|\boldsymbol\alpha\|_1}{c_\star}}
            +\frac{2\|\boldsymbol\alpha\|_1}{c_\star}\right)~.
\]
\end{theorem}
\begin{proof}
The first inequality is $1-\rho\le-\log\rho$. By~\eqref{EQ:projection} applied to $T_s$, 
\[
   V_s=\sum_{x\in T_s}\log\xi_{r(x)}\le\sum_{x\in T_s}|\log\xi_{r(x)}|~.
\]
By the first bound of~\eqref{EQ:projection-bounds}, $f(\xi_{ui})\le\epsilon$ with
$\epsilon=\|\boldsymbol\alpha\|_1/c_\star$ for every production, so
lemma~\ref{LEM:f-inverse} bounds each term by $2\epsilon+\sqrt{2\epsilon}$. There are
at most $s_G$ terms.
\end{proof}

\paragraph{Remarks.}
\begin{itemize}
    \item[(i)]
The bound only involves the counts of the productions used by the trees $T_s$. It
holds without any assumption on the production probabilities: they can be arbitrarily
small, the PCFG can be close to supercritical or close to singular, and the type graph
need not be irreducible. What matters is that every production has been observed many
times in complete trees, not that it is likely.
    \item[(ii)]
This rate is not sharp. For the single-type grammar $s\to s\,s\mid a$, the forest
identity gives $c_{s\to a}=c_{s\to ss}+h_s$, and a direct calculation shows that
$1-\rho_s=O(1/c_\star)$. The third bound of~\eqref{EQ:projection-bounds} gives
in fact the better rate $V_v\le\|\boldsymbol\alpha\|_1/h_v$ for the types 
that label many roots of the forest.
\end{itemize}

\subsection{Why this is not enough}
\label{SEC:projected-not-enough}

Applied to the loaded counts $\mathbf d(t)=\mathbf c(t)+\boldsymbol\alpha$ of the
{\Polya} grammar, theorem~\ref{THM:halting-rate} states that the PCFG whose
probabilities are frozen at the current values $\mathbf p(t)$ halts with probability
$1-O(c_\star(t)^{-1/2})$. This is a statement about the frozen PCFG. The {\Polya}
grammar instead updates its probabilities whenever a node completes.

Comparing the two processes requires controlling the number of steps over which their
probabilities have time to drift apart. The probabilities $p_{ui}(t)$ can only change
appreciably after a number of completions of order $d_{ui}(t)$, so the comparison is
cheap for trees whose cost
\[
   L(T)~=~\sum_{u,i}\frac{N_{ui}(T)}{d_{ui}}
\]
remains of order one, and hopeless beyond. A halting probability says nothing about
the size of the trees. A critical PCFG halts with probability one, yet the probability
that its tree has more than $N$ nodes decays like $N^{-1/2}$. The projected PCFG does
not help either because conditioning on halting leaves a critical PCFG unchanged.

What the comparison needs is the probability that the frozen PCFG halts \emph{with a
cost of order one}, for instance
\[
   \widehat\rho_s~=~\sum_{T\in\mathcal C_s}P_{\mathbf p}(T)\,e^{-L(T)}~\le~\rho_s~,
\]
which accounts for both the failure to halt and the excessive size of the trees. The
next section shows that projecting with $\widehat\rho$ instead of $\rho$ preserves the
structure of the projection identity, at the price of an additional term
$\sum_{u,i}c_{ui}/d_{ui}\le|R|$ in its right-hand side. This term remains bounded
because the penalty $1/d_{ui}$ charged for each use of production $(u,i)$ is inversely
proportional to its count. The same argument then yields a rate for $\widehat\rho_s$, and the
tilted projected PCFG has exponential moments.

% ============================================================
\section{Tilted projected PCFG}
\label{SEC:tilted}
% ============================================================

We keep the setting of section~\ref{SEC:projected}, with $F$ the finite forest of complete
parse trees with production counts $\mathbf c=(c_{ui})$ and root counts
$\mathbf h=(h_v)$. The smoothing coefficients are $\boldsymbol\alpha>0$, and the
production probabilities are $p_{ui}=d_{ui}/d_u$ with $d_{ui}=c_{ui}+\alpha_{ui}$. We
write $|R|=\sum_u|R_u|$ for the number of productions,
$\alpha_{\min}=\min_{u,i}\alpha_{ui}$, and $c_\star=\min_{u,i}c_{ui}$.

\subsection{Tilted halting probabilities}

Charging $1/d_{ui}$ for each use of production $(u,i)$, let the \textbf{cost} of a 
tree $T\in\mathcal C_s$ be
\[
   L(T)~=~\sum_{u,i}\frac{N_{ui}(T)}{d_{ui}}~.
\]
A tree has cost of order one when it uses each production a number of times comparable
to its count. This unit is scale free: a production that has been used often is cheap,
a production that has been used rarely is expensive. Define the \textbf{tilted halting
probability} of a start type $s$ as
\[
   \widehat\rho_s~=~\sum_{T\in\mathcal C_s}P_{\mathbf p}(T)\,e^{-L(T)}~.
\]
With the convention $L=+\infty$ when the derivation does not halt, 
$\widehat\rho_s=\mathbb E_{\mathbf p}\big[e^{-L}\big]$, where
$\mathbb E_{\mathbf p}$
denotes the expectation for the PCFG with probabilities $\mathbf p$ started from~$s$. 
Comparing with $\rho_s=\mathbb E_{\mathbf p}\big[\indic_{\{L<\infty\}}\big]$
shows how the tilt penalizes large trees.

Using the same splitting argument as for~\eqref{EQ:halting-fixed-point},
\begin{equation}
  \label{EQ:tilted-fixed-point}
  \widehat\rho_s~=~\sum_{i\in R_s}p_{si}\,e^{-1/d_{si}}\prod_{v\in V}\widehat\rho_v^{A_{vsi}}~.
\end{equation}
Since $\mathbf p>0$ and $\mathcal C_s$ is not empty, $0<\widehat\rho_s\le\rho_s\le1$. We write
$\widehat V_s=-\log \widehat\rho_s\ge0$.

\paragraph{Interpretation}
Draw a random budget $E\sim\mathrm{Exp}(1)$, independent of the PCFG, and kill the
derivation as soon as its accumulated cost exceeds $E$. Since $P(E>L)=e^{-L}$, the
quantity $\widehat\rho_s$ is the probability that the derivation started from type $s$ halts
within its budget. In contrast with $\rho_s$, the tilted halting probability $\widehat\rho_s$ 
accounts both for the failure to halt and for the excessive size of the trees.

\subsection{Tilted projected PCFG}

Define
\[
   \widehat\xi_{ui}~=~\frac{e^{-1/d_{ui}}\prod_v\widehat\rho_v^{A_{vui}}}{\widehat\rho_u}~,
   \qquad
   \widehat p_{ui}~=~p_{ui}\,\widehat\xi_{ui}~.
\]
By~\eqref{EQ:tilted-fixed-point}, $\sum_{i\in R_u}\widehat p_{ui}=1$.
We can now mirror the steps of section~\ref{SEC:projected}.

\medskip
\begin{definition}[Tilted Projected PCFG]
The PCFG with production probabilities $\widehat{\mathbf p}$ defined above is called the
\textbf{tilted projected PCFG}.
\end{definition}

\medskip
\begin{lemma}[Tilted projection]
\label{LEM:tilted-projection}
For every start type $s\in V$ and every tree $T\in\mathcal C_s$,
\begin{equation}
  \label{EQ:tilted-projection}
  P_{\widehat{\mathbf p}}(T)~=~\frac{P_{\mathbf p}(T)\,e^{-L(T)}}{\widehat\rho_s}
  \qquad\text{that is}\qquad
  \widehat\rho_s~=~e^{-L(T)}\prod_{x\in T}\widehat\xi_{r(x)}^{-1}~.
\end{equation}
Consequently the tilted projected PCFG halts with probability one from every type, and
its distribution over complete trees is the conditional distribution of the original
PCFG given that it halts within the budget $E$.
\end{lemma}
\begin{proof}
As in lemma~\ref{LEM:projection}, the factors $\widehat\rho_v$ telescope and the factors
$e^{-1/d_{r(x)}}$ multiply to $e^{-L(T)}$. Similarly, summing~\eqref{EQ:tilted-projection} over
$T\in\mathcal C_s$ gives total probability one.
\end{proof}

These statements extend to a finite ordered forest of start types
$\boldsymbol\sigma=(s_1,\dots,s_k)$, for instance the non-terminal children of a
production. The tilted projected PCFG generates independent trees for these roots, and
the corresponding quantities are $\widehat\rho_{\boldsymbol\sigma}=\prod_j\widehat\rho_{s_j}$ and
$\widehat V_{\boldsymbol\sigma}=\sum_j\widehat V_{s_j}$.

\subsection{Tilted projection identity}

\medskip
\begin{theorem}[Tilted projection identity]
\label{THM:tilted-identity}
With the notations above,
\begin{equation}
  \label{EQ:tilted-identity}
  \sum_{u,i}c_{ui}\,f(\widehat\xi_{ui})
  ~+~\sum_{v}h_v\,\widehat V_v
  ~+~\sum_{u,i}\alpha_{ui}\,\widehat\xi_{ui}
  ~=~\|\boldsymbol\alpha\|_1+\sum_{u,i}\frac{c_{ui}}{d_{ui}}
  ~\le~\|\boldsymbol\alpha\|_1+|R|~.
\end{equation}
\end{theorem}
\begin{proof}
The normalization of $\widehat{\mathbf p}$ gives
$\sum_{u,i}d_{ui}(\widehat\xi_{ui}-1)=0$ as in~\eqref{EQ:proof-normalization}. 

Since $\log\widehat\xi_{ui}=-1/d_{ui}+\widehat V_u-\sum_vA_{vui}\widehat V_v$,
lemma~\ref{LEM:forest-identity} gives
\[
  \sum_{u,i}c_{ui}\log\widehat\xi_{ui}
  ~=~-\sum_{u,i}\frac{c_{ui}}{d_{ui}}+\sum_vh_v\,\widehat V_v~.
\]
Subtracting and substituting $d_{ui}=c_{ui}+\alpha_{ui}$ gives the identity. 

The inequality follows from $c_{ui}\le d_{ui}$.
\end{proof}

The cost contributes the additional term $\sum_{u,i}c_{ui}/d_{ui}$, which is bounded by
the number of productions regardless of the counts. This is why the cost of a production
must be inversely proportional to its count. With costs $\lambda_{ui}$, the same
computation yields the additional term $\sum_{u,i}c_{ui}\lambda_{ui}$, which remains
bounded only if $\lambda_{ui}=O(1/c_{ui})$.

Writing $\kappa=\|\boldsymbol\alpha\|_1+|R|$, the non-negativity of all terms
in~\eqref{EQ:tilted-identity} yields
\begin{equation}
  \label{EQ:tilted-bounds}
  f(\widehat\xi_{ui})\le\frac{\kappa}{c_{ui}}~,\qquad
  \widehat\xi_{ui}\le\frac{\kappa}{\alpha_{ui}}~,\qquad
  \prod_v\widehat\rho_v^{\,h_v}\ge e^{-\kappa}~.
\end{equation}

\subsection{Rate}

\medskip
\begin{theorem}[Tilted halting rate]
\label{THM:tilted-rate}
There is a constant $K_G$, depending only on the grammar and on $\boldsymbol\alpha$,
such that, for every start type $s\in V$,
\[
   1-\widehat\rho_s ~\le~ \widehat V_s~\le~\frac{K_G}{\sqrt{\max(1,c_\star)}}~.
\]
\end{theorem}
One can take
$K_G=s_G\max\big(3\kappa+\sqrt{2\kappa}\,,\ 1/\alpha_{\min}+\log(\kappa/\alpha_{\min})\big)$,
where $s_G$ is the grammar-specific constant of theorem~\ref{THM:halting-rate}.
\begin{proof}
Let $T_s$ be the tree used in theorem~\ref{THM:halting-rate}.
By~\eqref{EQ:tilted-projection},
\[
   \widehat V_s~=~L(T_s)+\sum_{x\in T_s}\log\widehat\xi_{r(x)}~.
\]
\emph{1. Uniform bound.} 
Since $d_{ui}\ge\alpha_{\min}$, we have $L(T_s)\le|T_s|/\alpha_{\min}$. 
By the second bound of~\eqref{EQ:tilted-bounds},
$\log\widehat\xi_{ui}\le\log(\kappa/\alpha_{\min})$, which is non-negative because
$\kappa\ge|R|+\alpha_{\min}$. 
Hence $\widehat V_s\le s_G\big(1/\alpha_{\min}+\log(\kappa/\alpha_{\min})\big)$.

\emph{2. Rate.} 
Assume $c_\star\ge1$ and let $\epsilon=\kappa/c_\star$. Since
$d_{ui}\ge c_\star$ and $\kappa\ge1$, we have $L(T_s)\le|T_s|/c_\star\le|T_s|\,\epsilon$.
By the first bound of~\eqref{EQ:tilted-bounds} and lemma~\ref{LEM:f-inverse},
$|\log\widehat\xi_{ui}|\le2\epsilon+\sqrt{2\epsilon}$. Hence
$\widehat V_s\le s_G\big(3\epsilon+\sqrt{2\epsilon}\big)$. Finally
$\epsilon\le\kappa/\sqrt{c_\star}$ because $c_\star\ge1$.
\end{proof}

Since $\widehat\rho_s\le\rho_s$, theorem~\ref{THM:tilted-rate} contains
theorem~\ref{THM:halting-rate} up to constants. However it also says that the 
frozen PCFG halts \emph{with a cost of order one}, with a failure probability of order
$c_\star^{-1/2}$. The next corollary makes this explicit.

\subsection{Consequences}

Recall that $\widehat\rho_s=\mathbb E_{\mathbf p}[e^{-L}]$, with $L=+\infty$ when the
derivation does not halt.

\medskip
\begin{corollary}[Static cost estimates]
\label{COR:static-cost}
For every start type $s$ and every $x>0$,
\[
   P_{\mathbf p}(L\le x)~\ge~\widehat\rho_s-e^{-x}\,,
   \quad
   \mathbb E_{\mathbf p}\big[\min(L,1)\big]~\le~\frac{e}{e-1}\,\big(1-\widehat\rho_s\big)
   ~\le~\frac{e}{e-1}\,\widehat V_s~.
\]
In particular, $P_{\mathbf p}(L\le K_G+\log2)\ge\tfrac12e^{-K_G}$ uniformly, 
and the probability that the frozen PCFG fails to halt is at most $\frac{e}{e-1}K_G/\sqrt{\max(1,c_\star)}$.
\end{corollary}
\begin{proof}
For the first inequality,
$\widehat\rho_s=\mathbb E_{\mathbf p}[e^{-L}]\le P_{\mathbf p}(L\le x)+e^{-x}$. 

For the second, observe $1-e^{-y}\ge(1-e^{-1})\min(y,1)$ for all $y\in[0,+\infty]$.
Setting $y=L$ and taking the expectation,
$(1-e^{-1})\,\mathbb E_{\mathbf p}[\min(L,1)]\le1-\widehat\rho_s\le\widehat V_s$.

The particular cases respectively follow from the first inequality with theorem~\ref{THM:tilted-rate},
and from the second inequality recalling that $\min(L,1)\ge\indic_{L\ge1}$ is larger than the indicator of the non-halting event.
\end{proof}

\medskip
\begin{corollary}[Moments of the tilted projected PCFG]
\label{COR:tilted-moments}
Let $\mathbb E_{\widehat{\mathbf p}}$ denote the expectation for the tilted projected
PCFG started from type $s$. Then
\[
   \mathbb E_{\widehat{\mathbf p}}\big[e^{L}\big]~=~\frac{\rho_s}{\widehat\rho_s}~\le~e^{\widehat V_s}~,
   \qquad
   \mathbb E_{\widehat{\mathbf p}}\big[L^k\big]~\le~k!\,\big(e^{\widehat V_s}-1\big)
   \quad\text{for}\ k\ge1~.
\]
The relative entropy of the tilted projected PCFG with respect to the original PCFG is
\[
   \mathrm{KL}\big(P_{\widehat{\mathbf p}}\,\big\|\,P_{\mathbf p}\big)
   ~=~\widehat V_s-\mathbb E_{\widehat{\mathbf p}}[L]~\le~\widehat V_s~.
\]
\end{corollary}
\begin{proof}
By~\eqref{EQ:tilted-projection},
$\mathbb E_{\widehat{\mathbf p}}[e^L]=\widehat\rho_s^{-1}\sum_{T\in\mathcal C_s}P_{\mathbf p}(T)=\rho_s/\widehat\rho_s$.
The moment bounds follow from $L^k/k!\le e^L-1$. For the relative entropy, note that
$P_{\widehat{\mathbf p}}$ only gives positive probability to complete trees, on which
$P_{\mathbf p}$ is positive. The relative entropy is therefore the expectation under
$P_{\widehat{\mathbf p}}$ of
$\log\big(P_{\widehat{\mathbf p}}(T)/P_{\mathbf p}(T)\big)=\widehat V_s-L(T)$, and
the probability that $P_{\mathbf p}$ gives to derivations that never halt plays no role.
\end{proof}

Combining corollary~\ref{COR:tilted-moments} with theorem~\ref{THM:tilted-rate} and
the inequality $e^{V}-1\le V\,e^{V}$ gives, for every start type $s$ and every $k\ge1$,
\begin{equation}
  \label{EQ:tilted-moment-rate}
  \mathbb E_{\widehat{\mathbf p}}\big[e^{L}\big]~\le~e^{K_G}~,
  \qquad
  \mathbb E_{\widehat{\mathbf p}}\big[L^k\big]~\le~
  \frac{k!\,K_G\,e^{K_G}}{\sqrt{\max(1,c_\star)}}~.
\end{equation}
In words, the exponential moment of the cost under the tilted projected PCFG is bounded
by a constant that only depends on the grammar and on $\boldsymbol\alpha$, and each
fixed moment of the cost tends to zero like $c_\star^{-1/2}$.

\paragraph{Remarks}
\begin{itemize}
    \item[(i)] 
As in section~\ref{SEC:projected}, these results make no assumption on the
production probabilities. The probabilities can be arbitrarily small, the type graph
need not be irreducible, and the probabilities can be close to a singular regime. The
only structural input is the forest identity.
    \item[(ii)]
Corollary~\ref{COR:static-cost} bounds the cost of the trees generated by the PCFG
whose probabilities are frozen at their current values $\mathbf p=\mathbf p(\mathbf d(t))$.
The {\Polya} grammar starts from the same probabilities but updates them whenever a node
completes. A tree of cost $L$ uses each production $(u,i)$ at most $L\,d_{ui}$ times, so
each count $d_{ui}$ increases by a relative amount of at most $L$ while the tree is
generated. The next section uses the moments~\eqref{EQ:tilted-moment-rate} to show that
these updates do not spoil the estimates of corollary~\ref{COR:static-cost}.
\end{itemize}
% ============================================================
\section{Closeness in relative entropy}
\label{SEC:closeness}
% ============================================================

This section compares the {\Polya} grammar with the tilted projected PCFG of
section~\ref{SEC:tilted}, and transfers the static estimates of
corollary~\ref{COR:static-cost} to the {\Polya} grammar.

We keep the setting of the previous sections: $F$ is a finite forest of complete parse
trees with production counts $\mathbf c$ and root counts $\mathbf h$, the smoothing
coefficients are $\boldsymbol\alpha>0$, and $c_\star=\min_{u,i}c_{ui}$. The derivations
of this section start from the loaded counts $\mathbf d=\mathbf c+\boldsymbol\alpha$ of $F$,
with probabilities $\mathbf p=\mathbf p(\mathbf d)$, and then update them. We also write $m_{\max}=\max_{u,i}\sum_vA_{vui}$, $k_{\max}=\max(1,m_{\max})$, and
$r_{\max}=\max_u|R_u|$.

\subsection{Derivations from an ordered forest}

Let $\boldsymbol\sigma=(s_1,\dots,s_k)$ be an ordered forest of start types with
$1\le k\le k_{\max}$, for instance a single root, or the non-terminal children of a
production. A \textbf{partial derivation} $\omega$ is an ordered forest obtained from
the roots $\boldsymbol\sigma$ by repeatedly expanding the leftmost non-terminal leaf. We
write $\omega\cdot i$ for the partial derivation obtained by expanding the leftmost
non-terminal leaf of $\omega$ with production $i$, $u(\omega)$ for the type of that
leaf, and $\mathbf k(\omega)=(k_{ui}(\omega))$ for the counts, by production, of the
complete nodes of $\omega$. The partial derivation is complete when all its leaves are
terminal.

An \textbf{expansion rule} $\mathbf r$ assigns to each incomplete partial derivation
$\omega$ a probability vector $\mathbf r(\omega)$ on $R_{u(\omega)}$. Starting from
$\boldsymbol\sigma$ and repeatedly expanding the leftmost non-terminal leaf with a
production drawn from $\mathbf r(\omega)$ defines a random sequence of productions,
finite if the derivation completes, infinite otherwise. We consider three rules.
\begin{itemize*}
  \item The PCFG rule $\mathbf r(\omega)=\mathbf p_{u(\omega)}$, which we simply denote
        $\mathbf p$, with law $P_{\mathbf p}^{\boldsymbol\sigma}$.
  \item The tilted projected rule $\mathbf r(\omega)=\widehat{\mathbf p}_{u(\omega)}$,
        which we simply denote $\widehat{\mathbf p}$, with law
        $P_{\widehat{\mathbf p}}^{\boldsymbol\sigma}$. It generates
        independent trees for the roots $s_1,\dots,s_k$ and completes with probability
        one by lemma~\ref{LEM:tilted-projection}.
  \item The \textbf{{\Polya} rule}
        $\mathbf r(\omega)=\mathbf p_{u(\omega)}\big(\mathbf d+\mathbf k(\omega)\big)$,
        that is,
        \[
          r_i(\omega)~=~\frac{d_{ui}+k_{ui}(\omega)}{d_u+k_u(\omega)}
          \qquad\text{with}\quad u=u(\omega)~,
        \]
        which we denote $\text{\Polya}(\mathbf d)$, with law
        $P_{\text{\Polya}(\mathbf d)}^{\boldsymbol\sigma}$. This is the {\Polya} grammar with
        initial loaded counts $\mathbf d$ started from the roots $\boldsymbol\sigma$.
\end{itemize*}
In all cases, the law of the derivation is indexed by the rule, and $\mathbb E$ with the
same indices denotes the corresponding expectation. The {\Polya} rule describes what the {\Polya} grammar does below a node, or below the
non-terminal children of a production, from the moment it starts exploring them until
they complete. During that period, all selections happen inside the corresponding
subtrees, because the leaves to their left are terminal and the leftmost non-terminal
leaf is always expanded first. The loaded counts only change when nodes of these
subtrees complete, since an ancestor cannot complete before its descendants.

\paragraph{Why ordered forests with at most $k_{\max}$ roots.}
The following sections apply this analysis in two ways. The simplest compares the
subtrees generated below a leftmost non-terminal node of type $u$, so that $k=1$. The
second compares these subtrees conditioned on the production $(u,i)$ selected to expand
this node, which amounts to comparing the forests whose roots are the
$k=m_{ui}\le m_{\max}\le k_{\max}$ non-terminals generated by that production. More
generally, the analysis applies to any group of consecutive non-terminal children of a
single node, because no node outside their subtrees completes before all of them have
completed. Bounding $k$ by $k_{\max}$ makes all constants depend only on the grammar and
on $\boldsymbol\alpha$.

Although the analysis extends to any finite number of roots, we cannot apply it at once
to all the non-terminal leaves of a partial parse tree of the {\Polya} grammar. These
leaves are children of different nodes. When the children of one node complete, this
node and possibly some of its ancestors complete as well, and update the counts before
the next leaf is explored, something we do not model here.

The cost $L=\sum_{u,i}N_{ui}/d_{ui}$ of a sequence of productions is defined as in
section~\ref{SEC:tilted}, with $L=+\infty$ when the derivation does not complete, and
we write $U=\min(L,1)$.

\subsection{The closeness lemma}

For an expansion rule $\mathbf r$, an incomplete partial derivation $\omega$, and
$n\ge0$, let $\mathbf P_{\mathbf r}(n,\omega)$ be the law of the sequence of
productions selected during the next $n$ expansions starting from $\omega$, or until the
derivation completes, whichever comes first. For $n\ge1$, these laws factor as
\begin{equation}
  \label{EQ:law-factor}
  \mathbf P_{\mathbf r}(n,\omega)(i,z)~=~r_i(\omega)\,\mathbf P_{\mathbf r}(n{-}1,\omega\cdot i)(z)~,
\end{equation}
where $i$ is the first production and $z$ the subsequent ones. When $\omega$ is complete
or $n=0$, the law is the point mass on the empty sequence.

\medskip
\begin{lemma}[Closeness in relative entropy]
\label{LEM:kl-closeness}
Let $\mathbf r'$ and $\mathbf r$ be two expansion rules, and let $Q$ denote the law of
the derivation from $\boldsymbol\sigma$ under the rule $\mathbf r'$. Assume that $Q$
completes with probability one, and let $\omega_0,\omega_1,\dots,\omega_N$ be the
successive partial derivations of a $Q$-distributed derivation, from
$\omega_0=\boldsymbol\sigma$ to the complete $\omega_N$. Then, for every $n\ge0$,
\[
  \mathrm{KL}\big(\mathbf P_{\mathbf r'}(n,\boldsymbol\sigma)\,\big\|\,\mathbf P_{\mathbf r}(n,\boldsymbol\sigma)\big)
  ~=~\mathbb E_Q\Big[\sum_{j<\min(n,N)}\mathrm{KL}\big(\mathbf r'(\omega_j)\,\big\|\,\mathbf r(\omega_j)\big)\Big]
  ~\le~D(\mathbf r'\|\mathbf r)~,
\]
where
$\displaystyle D(\mathbf r'\|\mathbf r)=\mathbb E_Q\Big[\sum_{j<N}\mathrm{KL}\big(\mathbf r'(\omega_j)\,\big\|\,\mathbf r(\omega_j)\big)\Big]$
is the \textbf{accumulated relative entropy}.
\end{lemma}
\begin{proof}
Abbreviate $Q^\omega_n=\mathbf P_{\mathbf r'}(n,\omega)$ and
$P^\omega_n=\mathbf P_{\mathbf r}(n,\omega)$, and let $\mathbb E^\omega$ denote the
expectation for the derivation that starts from $\omega$ under the rule $\mathbf r'$, with
successive partial derivations $\omega_0=\omega,\omega_1,\dots,\omega_N$. We prove by
induction on $n$ that, for every partial derivation $\omega$,
\begin{equation}
  \label{EQ:kl-unrolled}
  \mathrm{KL}\big(Q^\omega_n\,\big\|\,P^\omega_n\big)
  ~=~\mathbb E^\omega\Big[\sum_{j<\min(n,N)}\mathrm{KL}\big(\mathbf r'(\omega_j)\,\big\|\,\mathbf r(\omega_j)\big)\Big]~.
\end{equation}
Both sides are zero when $n=0$ or when $\omega$ is complete, because both laws are then
the point mass on the empty sequence, and the sum is empty.

Let $n\ge1$ and let $\omega$ be incomplete. By~\eqref{EQ:law-factor}, a sequence
starting with production $i$ and continuing with $z$ satisfies
\[
  \log\frac{Q^\omega_n(i,z)}{P^\omega_n(i,z)}
  ~=~\log\frac{r'_i(\omega)}{r_i(\omega)}
  +\log\frac{Q^{\omega\cdot i}_{n-1}(z)}{P^{\omega\cdot i}_{n-1}(z)}~.
\]
Taking the expectation under $Q^\omega_n(i,z)=r'_i(\omega)\,Q^{\omega\cdot i}_{n-1}(z)$,
and using $\sum_zQ^{\omega\cdot i}_{n-1}(z)=1$,
\begin{align}
  \mathrm{KL}\big(Q^\omega_n\,\big\|\,P^\omega_n\big)
  &~=~\sum_ir'_i(\omega)\log\frac{r'_i(\omega)}{r_i(\omega)}
     +\sum_ir'_i(\omega)\sum_zQ^{\omega\cdot i}_{n-1}(z)
       \log\frac{Q^{\omega\cdot i}_{n-1}(z)}{P^{\omega\cdot i}_{n-1}(z)}
  \nonumber\\
  &~=~\mathrm{KL}\big(\mathbf r'(\omega)\,\big\|\,\mathbf r(\omega)\big)
     +\sum_ir'_i(\omega)\,
      \mathrm{KL}\big(Q^{\omega\cdot i}_{n-1}\,\big\|\,P^{\omega\cdot i}_{n-1}\big)~.
  \label{EQ:kl-induction}
\end{align}
By the induction hypothesis~\eqref{EQ:kl-unrolled} applied to
$\omega\cdot i$, the last relative entropy is the expectation of the sum of the per-step
relative entropies along the derivation started from $\omega\cdot i$ during at most $n-1$
steps. A derivation from $\omega$ whose first production is $i$ continues as a derivation
from $\omega\cdot i$, so that
\begin{multline*}
    \mathrm{KL}\big(\mathbf r'(\omega)\,\big\|\,\mathbf r(\omega)\big)
  +\sum_ir'_i(\omega)\,
   \mathbb E^{\omega\cdot i}\Big[\sum_{j<\min(n-1,N)}\mathrm{KL}\big(\mathbf r'(\omega_j)\,\big\|\,\mathbf r(\omega_j)\big)\Big] \\
  ~=~\mathbb E^\omega\Big[\sum_{j<\min(n,N)}\mathrm{KL}\big(\mathbf r'(\omega_j)\,\big\|\,\mathbf r(\omega_j)\big)\Big]~,
\end{multline*}
where the first term is the term $j=0$ of the right-hand side. This
proves~\eqref{EQ:kl-unrolled}. Taking $\omega=\boldsymbol\sigma$ gives the equality of
the lemma.  The final inequality in the lemma holds because the 
per-step relative entropies are non-negative, 
so the sum increases when $\min(n,N)$ is replaced by $N$.
\end{proof}

The sum in this lemma is taken along the derivations of a reference rule that completes
with probability one, so that no horizon is needed.

\paragraph{Remark.}
Our first version of this argument compared the two rules in total variation, along a
fixed horizon of $N$ expansions. The induction is the same, with an inequality, and with
total variation distances as per-step errors. It only handles trees with
$N\ll c_\star^{1/2}$ nodes. The reason lies in the nature of the cost. The cost charges
each use of a production relative to its count, that is, relative to its probability,
since $1/d_{ui}=1/(p_{ui}\,d_u)$. Errors must be measured the same way. Total variation
measures them in absolute terms, without regard to where the probabilities lie in the
simplex. Relative entropy, the $\chi^2$ divergence and the squared Hellinger distance
instead agree, to second order, with the Fisher metric $\sum_i(\delta p_i)^2/p_i$, which
becomes Euclidean after the change of variables $p_i\mapsto\sqrt{p_i}$ that maps the
simplex onto a portion of a sphere. The proof uses two properties of this geometry. Its
weights $1/p_{ui}$ cancel the factor $p_{ui}$ in the variance of the counts, which makes
the bounds uniform in the size of the probabilities. And it is quadratic, so that centered
fluctuations add in quadrature. Over a derivation of cost of order one, their accumulated
contribution remains of order one. Total variation instead adds them linearly, and
accumulates a contribution proportional to the counts, which is not controlled by the
cost. We therefore accumulate errors with the relative entropy, and
convert the result into probabilities using square roots of probabilities, as the
Hellinger distance does.

\subsection{Accumulated relative entropy of the {\Polya} rule}

Let $\Xi=\kappa/\alpha_{\min}$ be the bound on the ratios $\widehat\xi_{ui}$ given
by~\eqref{EQ:tilted-bounds}, and let $C_\Xi$ be the smallest constant such that
\begin{equation}
  \label{EQ:chi-vs-kl}
  (z-1)^2~\le~C_\Xi\,\big(z\log z-z+1\big)\qquad\text{for all}\ 0<z\le\Xi~.
\end{equation}
It is finite because the ratio of the two sides is continuous on $(0,\Xi]$ and tends to
$2$ when $z\to1$ and to $1$ when $z\to0$.

We first record the properties of the tilted projected PCFG that the proof uses.

\medskip
\begin{lemma}[Centered counts]
\label{LEM:centered-counts}
Let $Q=P_{\widehat{\mathbf p}}^{\boldsymbol\sigma}$. For each node $x$ of the forest
generated by $Q$, let $k_{ui}(x)$ count the nodes expanded with production $(u,i)$ that
are complete when $x$ is expanded, let $k_u(x)=\sum_{i\in R_u}k_{ui}(x)$, and let
$S_{ui}(x)=k_{ui}(x)-\widehat p_{ui}\,k_u(x)$. Then $\mathbb E_Q[N^2]<\infty$, where
$N$ is the number of nodes of the forest, and, for every type $u$ and every
$i\in R_u$,
\begin{align}
  \label{EQ:wald-counts}
  \mathbb E_Q\big[N_{ui}\big]
  &~=~\widehat p_{ui}\;\mathbb E_Q\big[N_u\big]~,\\
  \label{EQ:centered-variance}
  \mathbb E_Q\Big[\sum_{x:\,u(x)=u}S_{ui}(x)^2\Big]
  &~=~\widehat p_{ui}\,(1-\widehat p_{ui})\;
     \mathbb E_Q\Big[\sum_{x:\,u(x)=u}k_u(x)\Big]~,
\end{align}
where the sums range over the nodes $x$ of type $u(x)=u$.
\end{lemma}
\begin{proof}
Since $N\le L\max_{u,i}d_{ui}$, corollary~\ref{COR:tilted-moments}
gives $\mathbb E_Q[N^k]<\infty$ for all $k\ge1$.

\emph{1. Construction.}
We realize $Q$ with independent random variables and label the
possible nodes by their addresses, that is, the index $j$ of their root in
$\boldsymbol\sigma$ followed by the ranks of their successive ancestors among the
non-terminal children of their parents. For every address $a$ and every type $v$, draw
an independent production $I^v_a\in R_v$ with law $\widehat{\mathbf p}_v$. The root of
address $j$ has type $s_j$. A node of address $a$ and type $v$ is expanded with
production $I^v_a$, and its non-terminal children receive the addresses obtained by
appending their ranks to $a$, and the types given by this production. Since each node
draws its production independently with law $\widehat{\mathbf p}$ given its type, this
construction generates the law $Q$. The leftmost expansion order is the depth-first order
of the addresses.

\emph{2. Martingale.} Consider any forest generated this way from fixed root types, let $y_1,\dots,y_M$ be its nodes in
depth-first order, and let $\mathcal H_m$ be the $\sigma$-field generated by the root types
and the productions of $y_1,\dots,y_{m-1}$. On the event $\{m\le M\}$, the node $y_m$ and
its type are $\mathcal H_m$-measurable, and the production of $y_m$ is independent of
$\mathcal H_m$ with law $\widehat{\mathbf p}_{u(y_m)}$, because it is drawn from a
variable $I^v_a$ that the earlier nodes have not used. Therefore the variables
\[
   \zeta_m~=~\indic_{\{m\le M,\ u(y_m)=u\}}\,
   \big(\indic_{\{r(y_m)=(u,i)\}}-\widehat p_{ui}\big)
\]
are bounded martingale differences with
$\mathbb E[\zeta_m^2\,|\,\mathcal H_m]=\widehat p_{ui}(1-\widehat p_{ui})\,
\indic_{\{m\le M,\ u(y_m)=u\}}$. 

With $\mathbb E[M]\le\mathbb E[N]<\infty$, Wald's first and second identities for martingales give
\begin{equation}
  \label{EQ:wald}
  \mathbb E\Big[\sum_{m\le M}\zeta_m\Big]=0\,,
  \quad
  \mathbb E\Big[\Big(\sum_{m\le M}\zeta_m\Big)^2\Big]
  =\widehat p_{ui}(1-\widehat p_{ui})\;
   \mathbb E\big[\#\{m\le M:\ u(y_m)=u\}\big]\,.
\end{equation}

\emph{3. Proving~\eqref{EQ:wald-counts}.} Apply the first identity of~\eqref{EQ:wald} to
the whole forest, for which $\sum_{m\le M}\zeta_m=N_{ui}-\widehat p_{ui}N_u$.

\emph{4. Proving~\eqref{EQ:centered-variance}.} 
Fix an address $a$, and a sequence $\pi$ of productions for the proper prefixes of $a$
such that, when these possible ancestors are expanded with $\pi$, the forest contains a
node of address $a$ and type $u$. Let $A_{a,\pi}$ be the event that the possible
ancestors of address $a$ are indeed expanded with $\pi$. This event only depends on the
variables $I^v_b$ of the proper prefixes $b$ of $a$. On $A_{a,\pi}$, let $x$ be the node of
address $a$. The nodes that are complete when $x$ is expanded are the nodes of the
subtrees rooted at the roots that precede the root of $x$, and at the left siblings of
the ancestors of $x$ and of $x$ itself. The root types of these subtrees are determined
by $\pi$, and the subtrees are generated by the variables $I^v_b$ of the addresses $b$
that are neither prefixes nor extensions of $a$, which are independent of $A_{a,\pi}$.
Therefore, on $A_{a,\pi}$, the pair $\big(S_{ui}(x),k_u(x)\big)$ coincides with the sum of
the $\zeta_m$ and the number of nodes of type $u$ of a forest with fixed root types,
generated independently of $A_{a,\pi}$. Applying the second identity
of~\eqref{EQ:wald} to that forest,
\[
   \mathbb E\big[\indic_{A_{a,\pi}}S_{ui}(x)^2\big]
   =\widehat p_{ui}(1-\widehat p_{ui})\,\mathbb E\big[\indic_{A_{a,\pi}}k_u(x)\big]~.
\]
Every node $x$ of type $u$ belongs to exactly one event $A_{a,\pi}$, namely its address and
the productions of its ancestors. Summing over the countably many pairs $(a,\pi)$
gives~\eqref{EQ:centered-variance}. The interchange of sum and expectation is justified
because all terms are non-negative.
\end{proof}

\medskip
\begin{lemma}
\label{LEM:accumulated-kl}
The accumulated relative entropy of the {\Polya} rule with respect to the tilted
projected rule satisfies
\[
   D\big(\widehat{\mathbf p}\,\big\|\,\text{\Polya}(\mathbf d)\big)
   ~\le~2\,C_\Xi\;\mathrm{KL}\big(P_{\widehat{\mathbf p}}^{\boldsymbol\sigma}\,\big\|\,P_{\mathbf p}^{\boldsymbol\sigma}\big)
   ~+~\Xi\,r_{\max}\;\mathbb E_{\widehat{\mathbf p}}^{\boldsymbol\sigma}\big[L^2\big]
   ~\le~\frac{K_1}{\sqrt{\max(1,c_\star)}}~,
\]
where $K_1$ only depends on the grammar and on $\boldsymbol\alpha$.
\end{lemma}

The first term measures how far the reference rule is from the frozen PCFG. The second
term measures how far the counts move, in units of the cost.

\begin{proof}
Fix an incomplete partial derivation $\omega$, let $u=u(\omega)$, abbreviate
$k_{ui}=k_{ui}(\omega)$ and $k_u=k_u(\omega)$, and define
$\beta_{ui}=d_u\,\widehat p_{ui}-d_{ui}=d_{ui}\,(\widehat\xi_{ui}-1)$
and $S_{ui}=k_{ui}-\widehat p_{ui}\,k_u$.

Since $\widehat p_{ui}\,(d_u+k_u)-(d_{ui}+k_{ui})=\beta_{ui}-S_{ui}$, we have
$\widehat p_{ui}-r_i(\omega)=(\beta_{ui}-S_{ui})/(d_u+k_u)$. Bounding the relative
entropy by the $\chi^2$ divergence and using $(\beta-S)^2\le2\beta^2+2S^2$,
\begin{multline}    
  \label{EQ:per-step}
  \mathrm{KL}\big(\widehat{\mathbf p}_u\,\big\|\,\mathbf r(\omega)\big)
  ~\le~\sum_{i\in R_u}\widehat p_{ui}\left(\frac{\widehat p_{ui}}{r_i(\omega)}-1\right) 
  ~=~\sum_{i\in R_u}\frac{\big(\widehat p_{ui}-r_i(\omega)\big)^2}{r_i(\omega)} 
  \\
  ~\le~\sum_{i\in R_u}\frac{(\beta_{ui}-S_{ui})^2}{d_u\,d_{ui}}
  ~\le~2\sum_{i\in R_u}\frac{\beta_{ui}^2}{d_u\,d_{ui}}
       +2\sum_{i\in R_u}\frac{S_{ui}^2}{d_u\,d_{ui}}~.\qquad
\end{multline}
The second inequality uses
$r_i(\omega)\,(d_u+k_u)^2=(d_u+k_u)(d_{ui}+k_{ui})\ge d_u\,d_{ui}$. In the first sum,
$\beta_{ui}^2/(d_ud_{ui})=p_{ui}(\widehat\xi_{ui}-1)^2$. 
Using inequality~\eqref{EQ:chi-vs-kl} and 
$\sum_ip_{ui}(\widehat\xi_{ui}-1)=0$, 
\begin{multline*}
   \sum_{i\in R_u}p_{ui}(\widehat\xi_{ui}-1)^2
   ~\le~C_\Xi\sum_{i\in R_u}p_{ui}\big(\widehat\xi_{ui}\log\widehat\xi_{ui}-\widehat\xi_{ui}+1\big) \\
   ~=~C_\Xi\sum_{i\in R_u}\widehat p_{ui}\log\widehat\xi_{ui}
   ~=~C_\Xi\,\mathrm{KL}\big(\widehat{\mathbf p}_u\,\big\|\,\mathbf p_u\big)~.\qquad
\end{multline*}
Hence
\begin{equation}
  \label{EQ:per-step-split}
  \mathrm{KL}\big(\widehat{\mathbf p}_u\,\big\|\,\mathbf r(\omega)\big)
  ~\le~2\,C_\Xi\;\mathrm{KL}\big(\widehat{\mathbf p}_u\,\big\|\,\mathbf p_u\big)
  ~+~2\sum_{i\in R_u}\frac{S_{ui}^2}{d_u\,d_{ui}}~.
\end{equation}

\emph{Summing.} Let $Q=P_{\widehat{\mathbf p}}^{\boldsymbol\sigma}$. Each
partial derivation $\omega_j$ in the definition of $D$ in lemma~\ref{LEM:kl-closeness}
is the state just before the
expansion of a node $x$ of the forest generated by $Q$, with $u(\omega_j)=u(x)$ and
$k_{ui}(\omega_j)=k_{ui}(x)$ in the notation of lemma~\ref{LEM:centered-counts}. Summing
\eqref{EQ:per-step-split} over the nodes $x$ and taking expectations,
\begin{multline*}
   D\big(\widehat{\mathbf p}\,\big\|\,\text{\Polya}(\mathbf d)\big)
   ~\le~2\,C_\Xi\;\mathbb E_Q\Big[\sum_x\mathrm{KL}\big(\widehat{\mathbf p}_{u(x)}\,\big\|\,\mathbf p_{u(x)}\big)\Big] \\
   ~+~2\sum_{u}\sum_{i\in R_u}\frac{1}{d_u\,d_{ui}}\;
      \mathbb E_Q\Big[\sum_{x:\,u(x)=u}S_{ui}(x)^2\Big]~.
\end{multline*}

\emph{First term.} By~\eqref{EQ:wald-counts},
\[
   \mathbb E_Q\Big[\sum_x\mathrm{KL}\big(\widehat{\mathbf p}_{u(x)}\,\big\|\,\mathbf p_{u(x)}\big)\Big]
   = \sum_{u,i}\mathbb E_Q[N_u]\,\widehat p_{ui}\log\widehat\xi_{ui}
   = \sum_{u,i}\mathbb E_Q[N_{ui}]\log\widehat\xi_{ui}~.
\]
The last sum is the expectation of $\sum_{u,i}N_{ui}\log\widehat\xi_{ui}$, which is finite
because $\mathbb E_Q[N]<\infty$. Grouping the nodes of the forest by their production, this
quantity is $\sum_x\log\widehat\xi_{r(x)}$, where $x$ ranges over the non-terminal nodes
of the forest. The forest generated by $Q$ is almost surely a sequence of complete trees
$T_1,\dots,T_k$ with roots of types $s_1,\dots,s_k$. Taking the logarithm
of~\eqref{EQ:tilted-projection} for each tree gives
\[ \sum_{x\in T_j}\log\widehat\xi_{r(x)}=-\log\widehat\rho_{s_j}-L(T_j)
=\widehat V_{s_j}-L(T_j)~.
\]
Summing over the trees, $\displaystyle 
\sum_x\log\widehat\xi_{r(x)}=\widehat V_{\boldsymbol\sigma}-L$, and therefore
\[
   \sum_{u,i}\mathbb E_Q[N_{ui}]\log\widehat\xi_{ui}~=~\mathbb E_Q\big[\widehat V_{\boldsymbol\sigma}-L\big]~,
\]
where $\widehat V_{\boldsymbol\sigma}=\sum_j\widehat V_{s_j}$ is the tilted value of the
forest of roots, as in section~\ref{SEC:tilted}, and $L=\sum_jL(T_j)$ is the cost of the
forest. Finally, corollary~\ref{COR:tilted-moments}, applied to each root, gives
$\mathbb E_Q\big[\widehat V_{\boldsymbol\sigma}-L\big]
=\mathrm{KL}\big(P_{\widehat{\mathbf p}}^{\boldsymbol\sigma}\,\big\|\,P_{\mathbf p}^{\boldsymbol\sigma}\big)$,
because the trees of the forest are independent under both laws.

\emph{Second term.} By~\eqref{EQ:centered-variance}, and because the sum of $k_u(x)$ over
the nodes $x$ of type $u$ counts pairs of nodes of type $u$, hence is at most $N_u^2/2$,
\[
   \mathbb E_Q\Big[\sum_{x:\,u(x)=u}S_{ui}(x)^2\Big]
   ~\le~\widehat p_{ui}\;\mathbb E_Q\Big[\sum_{x:\,u(x)=u}k_u(x)\Big]
   ~\le~\tfrac12\,\widehat p_{ui}\;\mathbb E_Q\big[N_u^2\big]~.
\]
Since $\widehat p_{ui}/d_{ui}=\widehat\xi_{ui}/d_u\le\Xi/d_u$ and $d_{ui}\le d_u$, the
second term is at most
\[
   \Xi\,r_{\max}\;\mathbb E_Q\Big[\sum_u\frac{N_u^2}{d_u^2}\Big]
   ~\le~\Xi\,r_{\max}\;\mathbb E_Q\Big[\Big(\sum_{u,i}\frac{N_{ui}}{d_{ui}}\Big)^2\Big]
   ~=~\Xi\,r_{\max}\;\mathbb E_Q\big[L^2\big]~.
\]

\emph{Rate.} Since the forest has $k\le k_{\max}$ independent roots, 
the relative entropy is
$\sum_j\big(\widehat V_{s_j}-\mathbb E_Q[L_j]\big)\le\sum_j\widehat V_{s_j}$ and
$\mathbb E_Q[L^2]\le k\sum_j\mathbb E_Q[L_j^2]$, where $L_j$ is the cost of the tree of
root $s_j$. Theorem~\ref{THM:tilted-rate} and~\eqref{EQ:tilted-moment-rate} bound both
by multiples of $1/\sqrt{\max(1,c_\star)}$.
\end{proof}

\subsection{From relative entropy to the {\Polya} grammar}

At this point, lemmas~\ref{LEM:kl-closeness} and~\ref{LEM:accumulated-kl} bound the
relative entropy of the first $n$ productions of the tilted projected PCFG with respect
to the {\Polya} rule by $D\lesssim c_\star^{-1/2}$, uniformly in $n$. Under the tilted
projected PCFG, the derivation completes with probability one, and the event
$\{L\ge1\}$ has probability $O(c_\star^{-1/2})$ by~\eqref{EQ:tilted-moment-rate}. Any way
of converting a bound on the relative entropy into a bound on probabilities shows that
the {\Polya} rule also completes with a small cost with high probability. The question
is the rate.

Pinsker's inequality bounds $|P(B)-Q(B)|$ by $\sqrt{\mathrm{KL}(Q\|P)/2}$ uniformly over
events $B$. It is sharp for events whose probabilities are comparable under both laws,
but the events that matter here are rare under $Q$, and it would degrade the rate
$c_\star^{-1/2}$ to $c_\star^{-1/4}$. This would not suffice for the final argument, which
multiplies such bounds over a growing number of leaves. This is the geometric issue of
the remark following lemma~\ref{LEM:kl-closeness}, now on the interval $[0,1]$ of event
probabilities. For rare events, the right scale is the square root of the probability,
which resolves small probabilities because $q\mapsto\sqrt q$ has an infinite derivative
at zero.

The following lemma recalls a standard inequality, which reduces the comparison of two
laws to the comparison of two numbers in $[0,1]$. It is the data processing inequality for
the relative entropy, in the form called the ``fundamental inequality'' by
\citet{garivier-menard-stoltz-2019}. It is completed by two elementary lower bounds on the
relative entropy $\mathrm{kl}(q\|p)=q\log\frac qp+(1-q)\log\frac{1-q}{1-p}$ of two
Bernoulli distributions. The second one is the comparison between the squared Hellinger
distance and the relative entropy \citep[section~2.4]{tsybakov-2009}, written for
Bernoulli distributions. It provides the square roots.

\medskip
\begin{lemma}
\label{LEM:entropy-inequalities}
Let $Q$ and $P$ be probability distributions on a countable set, and let $f$ be a
function with values in $[0,1]$. Then
\[
   \mathrm{KL}(Q\|P)~\ge~\mathrm{kl}\big(\mathbb E_Q[f]\,\big\|\,\mathbb E_P[f]\big)~.
\]
Moreover, for all $q,p\in[0,1]$,
\begin{itemize*}
  \item[(a)] $\mathrm{kl}(q\|p)\ge q\log\frac1p-\log2$~,
  \item[(b)] $\mathrm{kl}(q\|p)\ge\big(\sqrt p-\sqrt q\big)^2$~.
\end{itemize*}
\end{lemma}
\begin{proof}
For the main inequality, given $\omega$, draw a Bernoulli variable with parameter
$f(\omega)$. Under $Q$ and $P$, this variable has parameters $\mathbb E_Q[f]$ and
$\mathbb E_P[f]$, and the relative entropy can only decrease under this transformation,
by convexity of $x\log x$.
(a) Drop the non-negative term $(1-q)\log\frac1{1-p}$ and bound
$q\log q+(1-q)\log(1-q)$ below by $-\log2$.
(b) The inequality $-\log y\ge2(1-\sqrt y)$ gives
$\mathrm{kl}(q\|p)\ge(\sqrt p-\sqrt q)^2+(\sqrt{1-p}-\sqrt{1-q})^2$.
\end{proof}

\medskip
\begin{theorem}[Subtree estimate]
\label{THM:subtree}
There are constants $x_G<\infty$, $\delta_G>0$ and $K_2<\infty$, depending only on the
grammar and on $\boldsymbol\alpha$, such that, for all count vectors
$\mathbf d=\mathbf c+\boldsymbol\alpha$ built from the counts of a finite complete
forest, and all ordered forests of start types $\boldsymbol\sigma$ with at most
$k_{\max}$ roots,
\[
   P_{\text{\Polya}(\mathbf d)}^{\boldsymbol\sigma}\big(L\le x_G\big)~\ge~\delta_G~,
   \qquad
   \mathbb E_{\text{\Polya}(\mathbf d)}^{\boldsymbol\sigma}\big[\min(L,1)\big]
   ~\le~\frac{K_2}{\sqrt{\max(1,c_\star)}}~.
\]
In particular, the probability that the {\Polya} grammar started from
$\boldsymbol\sigma$ with initial loaded counts $\mathbf d$ never completes is at most
$K_2/\sqrt{\max(1,c_\star)}$.
\end{theorem}
\begin{proof}
Let $Q=P_{\widehat{\mathbf p}}^{\boldsymbol\sigma}$ and let $D$ be the accumulated
relative entropy of lemma~\ref{LEM:accumulated-kl}. For $n\ge1$, let $Q_n$ and $P_n$ be
the laws of the first $n$ productions, or of all productions if the derivation completes
earlier, under the rules $\widehat{\mathbf p}$ and $\text{\Polya}(\mathbf d)$. By lemmas~\ref{LEM:kl-closeness} and~\ref{LEM:entropy-inequalities}, for all $n$ and
every function $f$ with values in $[0,1]$ that only depends on the first $n$ productions,
\[
   \mathrm{kl}\big(\mathbb E_{Q_n}[f]\,\big\|\,\mathbb E_{P_n}[f]\big)
   ~\le~\mathrm{KL}(Q_n\|P_n)~\le~D~.
\]

\emph{First inequality.} By~\eqref{EQ:tilted-moment-rate} with $k=1$ and independence
of the roots, $\mathbb E_Q[L]\le k_{\max}K_Ge^{K_G}$. Let $x_G=2k_{\max}K_Ge^{K_G}$, so
that $Q(L\le x_G)\ge\frac12$ by Markov's inequality. Let $A_n$ be the event that the
derivation completes within $n$ productions with cost at most $x_G$. This event only
depends on the first $n$ productions, and the sequence of events $A_n$ increases to
$\{L\le x_G\}$. Applying
the previous inequality to $f=\indic_{A_n}$, then lemma~\ref{LEM:entropy-inequalities}(a),
gives $P_n(A_n)\ge\exp\big(-(D+\log2)/Q_n(A_n)\big)$. Letting $n\to\infty$,
\[
   P_{\text{\Polya}(\mathbf d)}^{\boldsymbol\sigma}(L\le x_G)~\ge~\exp\big(-2(D+\log2)\big)
   ~\ge~\tfrac14\,e^{-2K_1}~=:~\delta_G~.
\]

\emph{Second inequality.} Let $f_n=\min(L,1)$ if the derivation completes within $n$
productions, and $f_n=1$ otherwise. This function only depends on the first $n$
productions, and it decreases to $\min(L,1)$ when $n\to\infty$, including on the event
that the derivation never completes, where both are equal to one. Applying the previous
inequality to $f_n$, then lemma~\ref{LEM:entropy-inequalities}(b), gives
$\sqrt{\mathbb E_{P_n}[f_n]}\le\sqrt{\mathbb E_{Q_n}[f_n]}+\sqrt D$. Letting $n\to\infty$ by
monotone convergence,
\[
   \mathbb E_{\text{\Polya}(\mathbf d)}^{\boldsymbol\sigma}\big[\min(L,1)\big]
   ~\le~\Big(\sqrt{\mathbb E_Q\big[\min(L,1)\big]}+\sqrt D\Big)^2
   ~\le~2\,\mathbb E_Q[L]+2D~.
\]
Both terms are bounded by multiples of $1/\sqrt{\max(1,c_\star)}$,
by~\eqref{EQ:tilted-moment-rate} and lemma~\ref{LEM:accumulated-kl}. The last statement
holds because $\min(L,1)=1$ when the derivation does not complete.
\end{proof}

Theorem~\ref{THM:subtree} holds uniformly over all states that the {\Polya} grammar can
reach, since the loaded counts of the {\Polya} grammar are always of the form
$\mathbf c+\boldsymbol\alpha$ where $\mathbf c$ counts the nodes of its complete forest.
Its first inequality says that each exploration has a fixed chance of completing with a
bounded cost. Its second inequality says that explorations started when all production
counts are large complete with high probability and with small cost. The remaining
sections use these two estimates to show that the {\Polya} grammar halts with
probability one.

% ============================================================
\section{Reduction to irreducible grammars}
\label{SEC:reduction}
% ============================================================

The estimates of the previous sections hold for any grammar without useless symbols.
The argument of section~\ref{SEC:endgame}, however, needs all production counts to grow, which
only happens when every non-terminal can reach every other one. This section reduces the
halting theorem to this case.

\medskip
\begin{definition}
A non-terminal $u\in V$ is \textbf{reachable} from a non-terminal $v\in V$ when $v$ can
be rewritten into a string containing $u$ through the application of well chosen
productions. Two non-terminals \textbf{communicate} when each is reachable from the
other. A grammar is \textbf{irreducible} when all its non-terminals communicate,
including each with itself.
\end{definition}

Communication is an equivalence relation on the non-terminals that are reachable from
themselves. Together with the singletons $\{u\}$ of the remaining non-terminals, its
classes partition $V$. Reachability induces a partial order on these classes, and we
index them $V_1,V_2,\dots$ along that order, so that a node labeled with a symbol of $V_j$
never produces a node labeled with a symbol of $V_i$ for $i>j$.

Following \citet{sevastyanov-1951} and \citet{jirina-1970}, the generation process can
be \textbf{restricted} to a class $V_j$. A parse tree whose root is labeled with a symbol
$s\in V_j$ only contains symbols of $\bigcup_{i\le j}V_i$. In the restricted process,
the symbols of $V_i$ for $i<j$ are treated as terminals, so that only the leaves labeled
with symbols of $V_j$ are expanded. For a {\Polya} grammar, the restricted process carries
the counts and smoothing coefficients of the productions of $V_j$ only. The restricted
grammar has no useless symbols. It is irreducible unless $V_j$ is a singleton whose
symbol does not reach itself, in which case the restricted process halts after one
expansion.

\medskip
\begin{theorem}[\citealp{sevastyanov-1951}]
\label{THM:sevastyanov-classes}
A PCFG generation process halts with probability $1$ if and only if, for every class
$V_j$ and every root symbol $s\in V_j$, the restricted process halts with probability $1$.
\end{theorem}

For {\Polya} grammars we only need the sufficient condition, which is the direction that
reduces the halting theorem to irreducible grammars.

\medskip
\begin{theorem}
\label{THM:reduction}
Assume that, for every class $V_j$, every root symbol $s\in V_j$, and every choice of
smoothing coefficients $\alpha_{ui}>0$, the restricted {\Polya} process halts with
probability $1$. Then the unrestricted {\Polya} process halts with probability~$1$, for
every root symbol and every choice of smoothing coefficients.
\end{theorem}
\begin{proof}
We prove by induction on $j$ that the unrestricted process halts with probability $1$
from any root symbol $s\in V_j$ and for any smoothing coefficients. For $j=1$, the
restricted and unrestricted processes coincide, because the symbols of $V_1$ only
produce symbols of $V_1$. Let $j>1$, assume the property for the classes $V_i$ with
$i<j$, and consider a root $s\in V_j$.

Let us sample an unrestricted parse tree with a root of type $s$ as follows.
First run the {\Polya} process restricted to class $V_j$. 
By the assumption of the theorem, this process halts with probability $1$.
Then, for each leaf of the generated parse tree whose type belongs to $\bigcup_{i<j} V_i$,
from left to right, run the unrestricted {\Polya} process from that leaf.
The first run uses the initial smoothing coefficients, and each following run uses
smoothing coefficients equal to the final loaded counts of the previous run.
Conditionally on the body and on the previous runs, each run is an unrestricted {\Polya}
process with given smoothing coefficients, so that it halts with probability $1$ by the
induction assumption. Since the body is finite, there are finitely many runs, 
and this multi-step process halts with probability one, producing a complete 
parse tree whose body is made of nodes with types in $V_j$ and whose legs are 
made of nodes with types in $\bigcup_{i<j} V_i$.

Running the unrestricted {\Polya} process from the same root $s\in V_j$ generates 
the same complete trees in depth first order by running the unrestricted leg process as soon
as the body process generates a leaf whose type belongs to $\bigcup_{i<j} V_i$, and resuming the body process as soon as the leg process halts.  

For any generated complete tree and any type $u$, both the multi-step process and the depth-first unrestricted process visit the nodes of type $u$ in the same order, and with the same loaded counts. For the nodes of the legs, this holds because the multi-step process sets each unrestricted run with smoothing coefficients that carry over the loaded counts from the previous runs. For the nodes of $V_j$, the depth-first process explores every leg to the left of a body node before expanding that node. When it expands a body node, every node of $V_j$ that is complete in the restricted process is therefore complete in the unrestricted process as well, and the legs neither use nor update the counts of the productions of $V_j$. Therefore both the multi-step process and the depth-first unrestricted process generate these same complete trees with the same probabilities. 
Since the multi-step process halts with probability 1, the probabilities of these complete trees sum to 1, and therefore the depth-first unrestricted process also halts with probability 1.
\end{proof}

\emph{Remark.}~
The quantification over all smoothing coefficients is not a convenience. The induction
consumes it, because each lower-class subtree is a {\Polya} process whose smoothing
coefficients are the loaded counts at the time its exploration starts.

\medskip
By theorem~\ref{THM:reduction}, theorem~\ref{THM:halting} holds for all grammars as soon
as it holds for irreducible grammars with arbitrary smoothing coefficients. From now on,
we therefore assume that the grammar is irreducible.

% ============================================================
\section{Halting of the {\Polya} grammar}
\label{SEC:endgame}
% ============================================================

This section proves that the {\Polya} grammar of an irreducible grammar halts with
probability one, for every choice of smoothing coefficients. Together with
theorem~\ref{THM:reduction}, this proves theorem~\ref{THM:halting}.

\paragraph{Roadmap.}
The final argument (section~\ref{SEC:endgame-halting}) is short. On a trajectory that
does not halt, the conditional probability of halting must tend to zero. The non-terminal
leaves of the current tree are explored one after the other, and
theorem~\ref{THM:subtree} bounds the failure of each exploration by
$K_2/\sqrt{c_\star}$, so this forces the number of leaves to grow faster than
$\sqrt{c_\star}$. On the other hand, the same theorem shows that, when all production
counts grow linearly, the number of leaves is on average at most of order $\sqrt t$.
These two facts are incompatible when $c_\star$ grows linearly. With slower growth of
$c_\star$ they no longer conflict, because the rate is governed by the smallest count,
whereas our bound on the number of leaves is governed by the largest ones.

Most of this section therefore proves that, on a trajectory that does not halt, all
production counts grow linearly (theorem~\ref{THM:linear-growth}), that is, no production
probability tends to zero. For a {\Polya} urn, whose counts are updated as soon as a
color is drawn, this is classical. The {\Polya} grammar only updates its counts when a node
completes, and the proof reduces to the urn at the price of controlling these delays. The
steps are as follows.
\begin{itemize*}
  \item Explorations below a leaf are derivations of the {\Polya} rule, so that
        theorem~\ref{THM:subtree} applies to them (corollary~\ref{COR:explorations}).
  \item Costs are measured relative to the counts, so the natural time scale is a clock
        that advances by $1/d_u$ at each expansion of type $u$. This is a logarithmic
        time scale, in which the first estimate of theorem~\ref{THM:subtree} is uniform
        (lemmas~\ref{LEM:clock} and~\ref{LEM:arrivals}).
  \item In this time scale, the counts grow at least exponentially, that is, at least
        like a small power of the number of steps (lemmas~\ref{LEM:clock-growth}
        and~\ref{LEM:propagation}).
  \item Explorations then become cheap fast enough for the accumulated cost of the
        delays to be finite (lemma~\ref{LEM:delayed-credits}).
  \item With finite delays, the urn identity gives linear growth
        (theorem~\ref{THM:linear-growth}).
\end{itemize*}

Throughout this section the grammar is irreducible. We write $\mathcal F_t$ for the
history of the process up to time $t$, that is, the sequence $\T_0,\dots,\T_t$. At a
time $t$ at which $\T_t$ has a non-terminal leaf, the production selected at time $t$
expands the leftmost one, whose type we denote $u_t$.
We write $\mathbf c(t)$, $\mathbf h(t)$ and $\mathbf d(t)=\mathbf c(t)+\boldsymbol\alpha$
for the counts of the complete forest $F_t$, and
$c_\star(t)=\min_{u,i}c_{ui}(t)$. We recall that $\alpha_u=\sum_{i\in R_u}\alpha_{ui}$, so
that $d_u(t)=c_u(t)+\alpha_u\ge\alpha_u$. Since nodes never stop being complete, these
counts are non-decreasing. The \textbf{spine} at time $t$ is the set of expanded nodes of $\T_t$
that are not complete, and $A_t$ denotes their number. Every non-terminal leaf of $\T_t$
is either the root or a child of a spine node, so that $\T_t$ has at most
$1+m_{\max}A_t$ non-terminal leaves.

\subsection{Explorations}

Let $\sigma$ be a stopping time and, on the event that $\T_\sigma$ has a non-terminal
leaf, let $x$ be the leftmost one. The \textbf{exploration below $x$} is the sequence of
productions selected from time $\sigma$ until $x$ completes. When $x$ is expanded at time
$\sigma$ with a production $(u,i)$ such that $m_{ui}\ge1$, the \textbf{exploration below
the children of $x$} is the sequence of productions selected after time $\sigma$ until
$x$ completes. We measure the cost $L$ of an exploration with the loaded counts
$\mathbf d(\sigma)$ at its start, as in section~\ref{SEC:closeness}, and we write
$U=\min(L,1)$.

\medskip
\begin{corollary}[Explorations]
\label{COR:explorations}
Let $\sigma$ be a stopping time. On the event that $\T_\sigma$ has a non-terminal leaf,
the exploration below its leftmost non-terminal leaf $x$ satisfies
\begin{equation}
  \label{EQ:exploration-bounds}
  P\big(L\le x_G\,\big|\,\mathcal F_\sigma\big)~\ge~\delta_G~,
  \qquad
  \mathbb E\big[U\,\big|\,\mathcal F_\sigma\big]~\le~\frac{K_2}{\sqrt{\max(1,c_\star(\sigma))}}~.
\end{equation}
The same holds conditionally on $\mathcal F_{\sigma+1}$ for the exploration below the
children of $x$, on the event that $x$ is expanded with a production $(u,i)$ such that
$m_{ui}\ge1$. In particular, each of these explorations fails to complete with
conditional probability at most $K_2/\sqrt{\max(1,c_\star(\sigma))}$.
\end{corollary}
\begin{proof}
By the discussion of the {\Polya} rule in section~\ref{SEC:closeness}, the exploration
below $x$ follows the {\Polya} rule started from the type of $x$ with initial loaded
counts $\mathbf d(\sigma)$. Selecting a production with $m_{ui}\ge1$ completes no node, so
the loaded counts at time $\sigma+1$ are still $\mathbf d(\sigma)$, and the exploration
below the children of $x$ follows the {\Polya} rule started from the ordered forest of
these children. These loaded counts are of the form $\mathbf c+\boldsymbol\alpha$, where
$\mathbf c$ counts the nodes of a finite complete forest, so the strong Markov property
and theorem~\ref{THM:subtree} give the bounds.
\end{proof}

\subsection{Type clocks}

We write $\zeta\in\mathbb N\cup\{\infty\}$ for the \textbf{halting time}, the first time
at which $\T_t$ has no non-terminal leaf, with $\zeta=\infty$ when the derivation does
not halt. The selections happen at the times $t<\zeta$.

The first estimate of theorem~\ref{THM:subtree} gives a fixed chance of completing with a
bounded cost, from any state. The cost charges each use of a production relative to its
count, so a bounded cost corresponds to a number of steps that grows with the counts.
To use this estimate repeatedly, we measure time in the same relative units. For each
type $u$, define the \textbf{clock}
\[
   \tau_u(t)~=~\sum_{\substack{s<\min(t,\zeta)\\[.3ex]u_s=u}}  w_s\,,
   \qquad
   w_s~=~\frac1{d_u(s)}~.
\]
It advances by $w_s\le g$ at each expansion of a node of type $u$, where
$g=1/\alpha_{\min}$, because $d_u\ge\alpha_u\ge\alpha_{\min}$. The constant $g$ also bounds
the cost $1/d_{ui}$ of a single selection, and we write $c_0=1+g$. Let $E_{ui}(t)$ count the selections of production $(u,i)$ before
time $t$, complete or not, and let $e_{ui}(t)=\alpha_{ui}+E_{ui}(t)$ and
$e_u(t)=\sum_{i\in R_u}e_{ui}(t)$. Since only selected nodes complete,
$d_{ui}(t)\le e_{ui}(t)$.

\medskip
\begin{lemma}[Clocks]
\label{LEM:clock}
For every type $u$ and every time $t$, $e_u(t)\le\alpha_u\,e^{\tau_u(t)}$. In particular a
type that is expanded infinitely often has $\tau_u(t)\to\infty$. Moreover, during an
exploration, every clock advances by at most the cost of the selections made so far,
measured with the loaded counts at the start of the exploration. In particular, it
advances by at most $L$ over the whole exploration.
\end{lemma}
\begin{proof}
Both $e_u$ and $\tau_u$ only change at the times $s<\zeta$ such that $u_s=u$. At such a
time, the selection increases $E_u$ by one, so that $e_u(s+1)=e_u(s)+1$, while
$\tau_u(s+1)=\tau_u(s)+w_s$. Summing $d_{ui}(s)\le e_{ui}(s)$ over $i\in R_u$ gives
$d_u(s)\le e_u(s)$. Using $\log(1+y)\le y$,
\[
   \log e_u(s+1)-\log e_u(s)~=~\log\Big(1+\frac1{e_u(s)}\Big)
   ~\le~\frac1{e_u(s)}~\le~\frac1{d_u(s)}~=~w_s~.
\]
At time $0$, $E_u(0)=0$, so that $e_u(0)=\alpha_u$ and $\tau_u(0)=0$. Summing the
increments over the times $s<t$ gives $\log\big(e_u(t)/\alpha_u\big)\le\tau_u(t)$. If $u$
is expanded infinitely often, then $E_u(t)\to\infty$, hence
$\tau_u(t)\ge\log\big(e_u(t)/\alpha_u\big)\to\infty$.

For the second statement, consider an exploration starting at time $\sigma$, as in
corollary~\ref{COR:explorations}. By the discussion of the {\Polya} rule in
section~\ref{SEC:closeness}, every selection made before the exploration completes belongs
to it. Each such selection of type $v$ selects a production $(v,j)$ and advances $\tau_v$
by $1/d_v(s)\le1/d_v(\sigma)\le1/d_{vj}(\sigma)$, because the counts are non-decreasing.
This is the cost charged to this selection. For an exploration below the children of a
node, the same holds because $\mathbf d(\sigma+1)=\mathbf d(\sigma)$.
\end{proof}

Lemma~\ref{LEM:clock} bounds the number of requests from above in clock time. The next
lemma bounds it from below: the requests of a production $(u,i)$ arrive at rate at least
$d_{ui}$ per unit of clock time $\tau_u$.

\medskip
\begin{lemma}[Arrivals in clock time]
\label{LEM:arrivals}
Let $(u,i)$ be a production, $T$ a finite stopping time, and $n\ge1$ an integer. Let
$\sigma_n$ be the time just after the $n$-th selection of $(u,i)$ after time $T$, with
$\sigma_n=\infty$ if there is none, and let $\tau_u(\infty)$ denote the limit of the clock.
Then
\[
   \mathbb E\big[\tau_u(\sigma_n)-\tau_u(T)\,\big|\,\mathcal F_T\big]~\le~\frac{n}{d_{ui}(T)}~.
\]
\end{lemma}
\begin{proof}
Let $a=d_{ui}(T)$. Since the counts are non-decreasing, $d_{ui}(s)\ge a$ for $s\ge T$. At
an expansion of type $u$ at time $s$, the production $(u,i)$ is selected with conditional
probability $p_{ui}(s)=d_{ui}(s)/d_u(s)=d_{ui}(s)\,w_s\ge a\,w_s$. For $t\ge T$, let $Y(t)$
count the selections of $(u,i)$ at the times $T\le s<t$, and let
\[
   C(t)~=~\sum_{\substack{T\le s<\min(t,\zeta)\\[.3ex] u_s=u}} ~ p_{ui}(s)
   ~\ge~a\,\big(\tau_u(t)-\tau_u(T)\big)~.
\]
Both start from $Y(T)=C(T)=0$. Between times $s$ and $s+1$, the increment of $Y-C$ is
$\indic_{\{(u,i)\text{ selected at time }s\}}-p_{ui}(s)\,\indic_{\{s<\zeta,\ u_s=u\}}$,
whose conditional expectation given $\mathcal F_s$ is zero. Hence $Y-C$ is a martingale
from time $T$, with increments bounded by one. For every integer $m$, the time
$\sigma_n\wedge(T+m)$ is a bounded stopping time, and optional stopping gives
\[
   \mathbb E\big[C\big(\sigma_n\wedge(T+m)\big)\,\big|\,\mathcal F_T\big]
   ~=~\mathbb E\big[Y\big(\sigma_n\wedge(T+m)\big)\,\big|\,\mathcal F_T\big]~\le~n~,
\]
where the inequality holds because at most $n$ selections of $(u,i)$ happen before
$\sigma_n$. Using the lower bound on $C$,
\[
   a\,\mathbb E\big[\tau_u\big(\sigma_n\wedge(T+m)\big)-\tau_u(T)\,\big|\,\mathcal F_T\big]~\le~n~.
\]
As $m\to\infty$, $\tau_u(\sigma_n\wedge(T+m))$ increases to $\tau_u(\sigma_n)$, and monotone
convergence gives the lemma.
\end{proof}

The following table summarizes the properties of the clocks used in the rest of this
section. Together, they relate the number of steps, the clock time, the requests and the
cost.
\begin{center}
\renewcommand{\arraystretch}{1.3}
\small\usefont{OT1}{ptm}{m}{n}
\begin{tabular}{lll}
  \toprule
  \bf Property & \bf Relation & \bf Source\\
  \midrule
  clock increment at an expansion of type $u$
    & $w_s=1/d_u(s)\le g$
    & definition\\
  cost of a selection of $(u,i)$
    & $1/d_{ui}\le g$
    & definition\\
  requests grow at most exponentially
    & $e_u(t)\le\alpha_u\,e^{\tau_u(t)}$
    & lemma~\ref{LEM:clock}\\
  clock time is bounded by cost
    & $\Delta\tau_v\le\Delta L$ during an exploration
    & lemma~\ref{LEM:clock}\\
  requests arrive at rate at least $d_{ui}$
    & $\mathbb E\big[\tau_u(\sigma_n)-\tau_u(T)\,\big|\,\mathcal F_T\big]\le n/d_{ui}(T)$
    & lemma~\ref{LEM:arrivals}\\
  \bottomrule
\end{tabular}
\end{center}

\subsection{Growth in clock time}

In clock time, the requests of a production $(u,i)$ arrive at a rate at least equal to
its count $d_{ui}$, and the first estimate of theorem~\ref{THM:subtree} credits a fixed
fraction of them after a bounded delay. The count is therefore multiplied by a fixed
factor, with a fixed probability, in every interval of clock time of bounded length. The
following lemma makes this precise. It only gives a crude rate, but any exponential
growth in clock time suffices for the next steps. Fix a production $(u,i)$, and define
\[
   R_{ui}(t)~=~\sum_{\substack{t\le s < \zeta\\[.3ex] u_s=u}} ~ \frac{w_s}{d_{ui}(s)}~.
\]
This sum is used twice below: to bound the delay of a selection that remains pending
(lemma~\ref{LEM:delayed-credits}), and to bound the fluctuations in the urn identity
(theorem~\ref{THM:linear-growth}).

\medskip
\begin{lemma}[Growth in clock time]
\label{LEM:clock-growth}
There are constants $0<\gamma\le1$, $b_1>0$ and $K_3<\infty$, depending only on the
grammar and on $\boldsymbol\alpha$, such that, for every production $(u,i)$,
\begin{itemize*}
  \item[(a)] for every finite stopping time $t$,
        $\mathbb E\big[R_{ui}(t)\,\big|\,\mathcal F_t\big]\le K_3/d_{ui}(t)$~;
  \item[(b)] almost surely on the event that $u$ is expanded infinitely often,
        $d_{ui}(t)\ge b_1\,e^{\gamma\tau_u(t)}$ for all large $t$.
\end{itemize*}
\end{lemma}

\begin{proof}
The proof cuts the clock time of type $u$ into \emph{blocks}. A block that starts at
a time $T$ ends when the clock $\tau_u$ has advanced by a fixed amount $b_0$. Write
$a=d_{ui}(T)$, and call \emph{requests} the selections of $(u,i)$. Steps 1--3 show
that the count $d_{ui}$ grows by a fixed factor during a block, with a fixed probability.
Step 4 shows that $1/d_{ui}$ contracts in expectation from one block to the next.
Steps 5 and 6 then establish the two statements.

\emph{Step 1: requests arrive fast.} Let $T$ be a finite stopping time, $a=d_{ui}(T)$,
and $J=\lceil a\rceil$, so that $J/a\le1+1/a\le c_0$. Let $\sigma_j$ be the time just
after the $j$-th selection of $(u,i)$ after time $T$, with $\sigma_j=\infty$ if there is
none. Lemma~\ref{LEM:arrivals} with $n=J$ gives
\begin{equation}
  \label{EQ:block-clock}
  \mathbb E\big[\tau_u(\sigma_J)-\tau_u(T)\,\big|\,\mathcal F_T\big]~\le~\frac Ja~\le~c_0~.
\end{equation}
In words, the first $J$ requests after time $T$ arrive within an expected clock time~$c_0$.

\emph{Step 2: many requests are cheap.} Let $W=4c_0$ and $b_0=W+x_G+1$. The block that
starts at $T$ ends at the first time $T'$ at which $\tau_u(T')-\tau_u(T)\ge b_0$, with
$T'=\infty$ if there is none. The window $W$ leaves time for the first $J$ requests to
arrive: by Markov's inequality and~\eqref{EQ:block-clock}, the event
$G=\{\tau_u(\sigma_J)-\tau_u(T)<W\}$ has conditional probability at least $3/4$. The
remaining clock time $b_0-W>x_G$ leaves time for their explorations to complete.

For $j\le J$, let
$F_j=\{\sigma_j<\infty,\ \tau_u(\sigma_j)-\tau_u(T)<W\}\in\mathcal F_{\sigma_j}$ be the
event that the $j$-th request arrives within the window. Call the $j$-th request a
\emph{success} if either $T'=\infty$, or $F_j$ holds and the exploration below the
children of the node it creates has cost at most $x_G$. When the production is
terminating, the node completes at once and this exploration has cost zero. The
alternative $T'=\infty$ is a convenience. An infinite block needs no estimate, and
counting all requests as successes on this event avoids conditioning on the block being
finite. We claim that
\[
   P\big(\text{success }j\,\big|\,\mathcal F_T\big)
   ~\ge~\delta_G\,P\big(F_j\,\big|\,\mathcal F_T\big)
        +P\big(T'=\infty,\,F_j^c\,\big|\,\mathcal F_T\big)
   ~\ge~\delta_G\,P\big(G\,\big|\,\mathcal F_T\big)
   ~\ge~\tfrac34\,\delta_G~.
\]
For the first inequality, the event $F_j$ is known at time $\sigma_j$, and on $F_j$,
corollary~\ref{COR:explorations} bounds below by $\delta_G$ the conditional probability
given $\mathcal F_{\sigma_j}$ that the exploration below the children costs at most $x_G$.
The second inequality holds because $\delta_G\le1$ and $G\subset F_j\cup\{T'=\infty\}$.
Indeed, on $G$, either $\sigma_J<\infty$, and then $\sigma_j\le\sigma_J$ gives $F_j$, or
$\sigma_J=\infty$, and then the clock advances by less than $W<b_0$ after time $T$, so
that $T'=\infty$.

The number $N_{\mathrm s}$ of successes lies between $0$ and $J$, and
$\mathbb E[N_{\mathrm s}\,|\,\mathcal F_T]\ge\frac34\delta_GJ$. Since
$\mathbb E[N_{\mathrm s}\,|\,\mathcal F_T]\le\frac12\delta_GJ
+J\,P(N_{\mathrm s}\ge\frac12\delta_GJ\,|\,\mathcal F_T)$, we obtain
\[
   P\big(N_{\mathrm s}\ge\tfrac12\delta_GJ\,\big|\,\mathcal F_T\big)~\ge~\tfrac14\delta_G~.
\]

\emph{Step 3: cheap requests complete within the block.} When $T'<\infty$, the node
created by a successful request completes before time $T'$. Indeed, $F_j$ gives
$\tau_u(\sigma_j)-\tau_u(T)<W$. The exploration below the children of this node starts at
time $\sigma_j$ and has cost at most $x_G$, so by lemma~\ref{LEM:clock} the clock $\tau_u$
advances by at most $x_G$ until the node completes. The completion therefore happens while
$\tau_u-\tau_u(T)<W+x_G<b_0$, that is, before time $T'$. It credits $(u,i)$. Distinct
successes create distinct nodes, none of which was complete at time $T$. Since $J\ge a$,
with conditional probability at least $\frac14\delta_G$, 
\[
  \text{either $T'=\infty$, ~ or} \quad
   d_{ui}(T')~\ge~a+\tfrac12\delta_GJ~\ge~\big(1+\tfrac12\delta_G\big)\,d_{ui}(T)~.
\]
Every finite block advances the clock by at most $b_0+g$, because each increment of the
clock is at most~$g$. An infinite block advances it by less than $b_0$.

\emph{Step 4: successive blocks.} Starting from $T_0=t$, let $T_{j+1}$ be the end of the
block that starts at $T_j$, with $T_{j+1}=\infty$ after an infinite block. Let
$X_j=1/d_{ui}(T_j)$, with $X_j=0$ when $T_j=\infty$. Since the counts are non-decreasing,
$X_{j+1}\le X_j$. By step~3, with conditional probability at least $\frac14\delta_G$, either
$X_{j+1}=0$ or $X_{j+1}\le X_j/(1+\frac12\delta_G)$. Therefore,
\[
   \mathbb E\big[X_{j+1}\,\big|\,\mathcal F_{T_j}\big]~\le~\theta\,X_j~,
   \quad\text{for} ~
   \theta = 1-\tfrac14\delta_G\Big(1-\frac1{1+\tfrac12\delta_G}\Big) < 1~,
\]
and $\mathbb E[X_j\,|\,\mathcal F_t]\le\theta^jX_0$.

\emph{Step 5: proof of (a).} During the block that starts at $T_j$, the counts satisfy
$d_{ui}\ge d_{ui}(T_j)$ and the clock advances by at most $b_0+g$. Each block therefore
contributes at most $(b_0+g)X_j$ to $R_{ui}(t)$, so that $R_{ui}(t)\le(b_0+g)\sum_jX_j$.
Then, since $X_0=1/d_{ui}(t)$,
\[
   \mathbb E\big[R_{ui}(t)\,\big|\,\mathcal F_t\big]~\le~\frac{b_0+g}{1-\theta}\,X_0
   ~=~\frac{K_3}{d_{ui}(t)}~,
   \qquad K_3~=~\frac{b_0+g}{1-\theta}~.
\]

\emph{Step 6: proof of (b).} Apply the construction of step~4 from $t=0$. Since
$X_0\le1/\alpha_{ui}$, Markov's inequality gives
$P(X_j>\theta^{j/2}/\alpha_{ui})\le\theta^{j/2}$. These probabilities have a finite sum,
so, by Borel--Cantelli,  $X_j\le\theta^{j/2}/\alpha_{ui}$ almost surely for all large $j$. 
On the event that $u$ is expanded infinitely often, $\tau_u\to\infty$ 
by lemma~\ref{LEM:clock}, so all the
blocks are finite, and $\tau_u(T_{j+1})\le(j+1)(b_0+g)$. For $T_j\le s<T_{j+1}$, we have
$\tau_u(s)\le(j+1)(b_0+g)$, hence, for all large $j$,
\[
   d_{ui}(s)~\ge~d_{ui}(T_j)~\ge~\alpha_{ui}\,\theta^{-j/2}
   ~\ge~\alpha_{ui}\,\theta^{-\frac12\big(\frac{\tau_u(s)}{b_0+g}-1\big)}
   ~=~ \alpha_{ui}\theta^{1/2} ~ \theta^{-\frac12\:\frac{\tau_u(s)}{b_0+g}} ~,
\]
which gives (b) with $\gamma=\min\big(1,-\frac12\frac{\log\theta}{b_0+g}\big)$ and
$b_1=\alpha_{\min}\,\theta^{1/2}$.
\end{proof}

\medskip
\begin{lemma}[Propagation]
\label{LEM:propagation}
Almost surely on the event $\{\zeta=\infty\}$, every type is expanded infinitely often,
and there are constants $\eta>0$ and $b>0$, depending only on the grammar and on
$\boldsymbol\alpha$, such that, eventually,
\[
   c_\star(t)~\ge~b\,e^{\eta\,\tau_u(t)}
   \qquad\text{for every type }u~.
\]
\end{lemma}
\begin{proof}
If the process does not halt, some type $u$ is expanded infinitely often. By
lemma~\ref{LEM:clock-growth}(b), every production $(u,i)$ then has $d_{ui}(t)\to\infty$,
hence completes infinitely often. A complete node expanded with $(u,i)$ has complete
children, and distinct nodes have distinct children, so that every type $v$ with
$A_{vui}>0$ satisfies $c_v(t)\ge c_{ui}(t)$. Hence $v$ completes, and is expanded,
infinitely often. Since the grammar is irreducible, every type is expanded infinitely
often.

Quantitatively, if $A_{vui}>0$, lemmas~\ref{LEM:clock-growth}(b) and~\ref{LEM:clock} give,
eventually,
\[
   b_1\,e^{\gamma\tau_u(t)}-\alpha_{ui}~\le~c_{ui}(t)~\le~c_v(t)~\le~e_v(t)~\le~\alpha_v\,e^{\tau_v(t)}~.
\]
Since $\tau_u\to\infty$, the left-hand side is eventually at least
$\frac12b_1e^{\gamma\tau_u(t)}$, and $\alpha_v\le\|\boldsymbol\alpha\|_1$, so that,
eventually,
\[
   \tau_v(t)~\ge~\gamma\,\tau_u(t)-K~,
   \qquad K~=~\log\frac{2\|\boldsymbol\alpha\|_1}{b_1}~.
\]
Following paths of length at most $|V|-1$ between types, and using $\gamma\le1$ and
$\tau_u\ge0$, gives $\tau_v(t)\ge\gamma^{|V|-1}\tau_u(t)-|V|K$ eventually, for all pairs of
types. Applying lemma~\ref{LEM:clock-growth}(b) to the productions of each type $v$ then
gives, eventually and for every type $u$,
\[
   \min_{v,j}d_{vj}(t)~\ge~b_1e^{-\gamma|V|K}\,e^{\eta\tau_u(t)}~=~2b\,e^{\eta\tau_u(t)}~,
   \qquad \eta~=~\gamma^{|V|}~,\quad b~=~\tfrac12b_1e^{-\gamma|V|K}~.
\]
Since $c_\star\ge\min_{v,j}d_{vj}-\|\boldsymbol\alpha\|_1$ and the clocks tend to
infinity, this gives the claim.
\end{proof}

Since every clock tends to infinity on $\{\zeta=\infty\}$, the smallest production count
$c_\star$ tends to infinity, exponentially fast in clock time. This is what makes
theorem~\ref{THM:subtree} bite: the bound $K_2/\sqrt{\max(1,c_\star)}$
of~\eqref{EQ:exploration-bounds} tends to zero, so that the explorations started at late
times complete with high probability and with a small cost. The next section uses that
this happens fast enough in clock time.

\subsection{Delayed credits}

Fix a production $(u,i)$. The selections of $(u,i)$ that have not yet completed at time
$s$ are counted by $D_{ui}(s)=e_{ui}(s)-d_{ui}(s)$. Their accumulated weight is
\[
   I_{ui}~=~\sum_{\substack{s<\zeta\\[.3ex]u_s=u}} ~ w_s\,\frac{D_{ui}(s)}{e_{ui}(s)}~.
\]
These delayed credits are what distinguishes the {\Polya} grammar from a {\Polya} urn.
In clock time, requests of $(u,i)$ arrive at a rate close to $e_{ui}$, and each of them
remains pending during the clock duration of its exploration, which is at most its cost.
By Little's law, the pending fraction $D_{ui}/e_{ui}$ is therefore of the order of the
mean cost of these explorations, which is $O(c_\star^{-1/2})$ by
theorem~\ref{THM:subtree}. The delayed credits are finite because $c_\star$ grows
exponentially in clock time, which makes this mean cost integrable.

\medskip
\begin{lemma}[Delayed credits]
\label{LEM:delayed-credits}
For every production $(u,i)$, $I_{ui}<\infty$ almost surely.
\end{lemma}
\begin{proof}
For each time $k<\zeta$, let $r_k$ be the production selected at time $k$, and
$\kappa_k\le\infty$ the first time at which the node expanded at time $k$ is complete.
This selection is pending at the times $s$ such that $k<s<\kappa_k$. Let
\[
   Z_k~=~\indic_{\{r_k=(u,i)\}}\sum_{\substack{k<s<\min(\kappa_k,\zeta)\\[.3ex] u_s=u}}
   ~\frac{w_s}{e_{ui}(s)}~.
\]
Since $D_{ui}(s)=e_{ui}(s)-d_{ui}(s)$ counts the times $k<s$ such that $r_k=(u,i)$ and
$\kappa_k>s$, exchanging the sums gives $I_{ui}=\sum_kZ_k$. When $(u,i)$ is terminating,
$\kappa_k=k+1$ and $Z_k=0$.

Assume that $(u,i)$ is selected at time $k$ and that $m_{ui}\ge1$. Consider the exploration below the children of the node
expanded at time $k$, with cost $L$ and $U=\min(L,1)$. Stop at the first time $\sigma'$ at which this exploration completes or its cost reaches
one. This is a stopping time, and the cost accumulated before $\sigma'$ is at most
$c_0U$, because the last selection costs at most $g$. By
lemma~\ref{LEM:clock} and $e_{ui}(s)\ge d_{ui}(s)\ge d_{ui}(k)$, the part of $Z_k$ before
$\sigma'$ is at most $c_0U/d_{ui}(k)$. If the node is still pending at time $\sigma'$,
then $U=1$, and the rest of $Z_k$ is at most $R_{ui}(\sigma')$, whose conditional
expectation given $\mathcal F_{\sigma'}$ is at most $K_3/d_{ui}(\sigma')\le K_3/d_{ui}(k)$
by lemma~\ref{LEM:clock-growth}(a). By~\eqref{EQ:exploration-bounds},
\[
   \mathbb E\big[Z_k\,\big|\,\mathcal F_{k+1}\big]
   ~\le~\frac{c_0+K_3}{d_{ui}(k)}\;\mathbb E\big[U\,\big|\,\mathcal F_{k+1}\big]
   ~\le~\frac{(c_0+K_3)\,K_2}{d_{ui}(k)\sqrt{\max(1,c_\star(k))}}~.
\]
Since $(u,i)$ is selected at time $k$ with probability $d_{ui}(k)\,w_k$ when $u_k=u$,
\begin{equation}
  \label{EQ:delayed-step}
  \mathbb E\big[Z_k\,\big|\,\mathcal F_k\big]
  ~\le~\frac{K_4\,w_k}{\sqrt{\max(1,c_\star(k))}}\,\indic_{\{u_k=u\}}~,
  \qquad K_4=(c_0+K_3)\,K_2~.
\end{equation}

Let $\mathcal K$ be the set of times $k$ such that $c_\star(k)\ge b\,e^{\eta\tau_u(k)}$. By
lemma~\ref{LEM:propagation}, on $\{\zeta=\infty\}$, all late times belong to $\mathcal K$.
Since this condition is known at time $k$,~\eqref{EQ:delayed-step} gives
\[
   \mathbb E\Big[\sum_{k\in\mathcal K}Z_k\Big]
   ~\le~\frac{K_4}{\sqrt b}\;\mathbb E\Big[\sum_{k:\,u_k=u}w_k\,e^{-\eta\tau_u(k)/2}\Big]
   ~\le~\frac{K_4}{\sqrt b}\;e^{\eta g/2}\int_0^\infty e^{-\eta y/2}\,dy~<~\infty~,
\]
because $w_k\,e^{-\eta\tau_u(k)/2}\le e^{\eta g/2}\int_{\tau_u(k)}^{\tau_u(k+1)}e^{-\eta y/2}dy$
when $u_k=u$, and these intervals are disjoint. Hence $\sum_{k\in\mathcal K}Z_k<\infty$
almost surely. On $\{\zeta=\infty\}$, only the finitely many times outside $\mathcal K$
remain, and each $Z_k$ is finite almost surely, since $\mathbb E[Z_k]\le K_4g$. On $\{\zeta<\infty\}$, the sum
defining $I_{ui}$ has finitely many terms.
\end{proof}

\subsection{Linear growth}

In a {\Polya} urn, a color is drawn with probability proportional to its count. In clock
time, its count therefore grows at a rate equal to itself, and the logarithm of the count
follows the clock up to a convergent martingale, so that all colors keep a positive
proportion.

In the {\Polya} grammar, the production $(u,i)$ is selected with probability
proportional to its completed count $d_{ui}$, whereas its requests are counted by
$e_{ui}\ge d_{ui}$. The difference is the pending fraction $D_{ui}/e_{ui}$, whose
accumulated weight in clock time is exactly the delayed credit $I_{ui}$.
The proof below makes this precise with the urn identity~\eqref{EQ:harmonic}, in which a harmonic
sum plays the role of $\log e_{ui}$. In essence, the logarithm of the number
of requests follows the clock, minus the delays, plus a convergent martingale.

\medskip
\begin{theorem}[Linear growth]
\label{THM:linear-growth}
Almost surely on the event $\{\zeta=\infty\}$, there is a random $c>0$ such that
$c_{ui}(t)\ge c\,t$ for every production $(u,i)$ and all large $t$.
\end{theorem}
\begin{proof}
\emph{The urn identity.} Fix a production $(u,i)$ and let
\[
   H_{ui}(t)~=~\sum_{j=0}^{E_{ui}(t)-1}\frac1{\alpha_{ui}+j}~.
\]
This harmonic sum is a discrete version of $\log\big(e_{ui}(t)/\alpha_{ui}\big)$:
\[
   \log\frac{e_{ui}(t)}{\alpha_{ui}}~\le~H_{ui}(t)~\le~\log\frac{e_{ui}(t)}{\alpha_{ui}}+\frac1{\alpha_{ui}}~.
\]
Its increments are simple: it increases by exactly $1/e_{ui}(t)$ when $(u,i)$ is selected
at time $t$, and it is constant otherwise. We split each increment into its conditional mean
given $\mathcal F_t$ and a centered remainder. At an expansion of type $u$, the production
$(u,i)$ is selected with probability $p_{ui}(t)=d_{ui}(t)/d_u(t)=d_{ui}(t)\,w_t$, so
that the conditional mean of the increment is
\[
   \frac{d_{ui}(t)\,w_t}{e_{ui}(t)}~=~w_t-w_t\,\frac{D_{ui}(t)}{e_{ui}(t)}~,
\]
a clock increment minus the pending fraction. The centered remainder is
\[
   \Delta M_{ui}(t)~=~\frac{\indic_{\{(u,i)\text{ selected at time }t\}}
      -d_{ui}(t)\,w_t\,\indic_{\{t<\zeta,\ u_t=u\}}}{e_{ui}(t)}~.
\]
Summing over the times $s<t$, with $M_{ui}(t)=\sum_{s<t}\Delta M_{ui}(s)$, gives
\begin{equation}
  \label{EQ:harmonic}
  H_{ui}(t)~=~\tau_u(t)-I_{ui}(t)+M_{ui}(t)~,
\end{equation}
where $I_{ui}(t)$ is the part of $I_{ui}$ before time $t$.

\emph{The martingale.} Since $e_{ui}(t)$ is known at time $t$, the increments
$\Delta M_{ui}(t)$ have conditional mean zero, and $M_{ui}$ is a martingale. At an
expansion of type $u$, $\Delta M_{ui}(t)$ is a centered Bernoulli variable with parameter
$p=d_{ui}(t)\,w_t$, divided by $e_{ui}(t)$. Its conditional variance is therefore
\[
   \frac{p\,(1-p)}{e_{ui}(t)^2}~\le~\frac{d_{ui}(t)\,w_t}{e_{ui}(t)^2}
   ~\le~\frac{w_t}{d_{ui}(t)}~,
\]
because $d_{ui}\le e_{ui}$. The variance of each increment is thus a clock increment
divided by the count. The noise becomes small when the count is large, and the sum of
these bounds over all times is $R_{ui}(0)$. By lemma~\ref{LEM:clock-growth}(a)
at $t=0$, where $d_{ui}(0)=\alpha_{ui}$,
\[
   \sup_t\,\mathbb E\big[M_{ui}(t)^2\big]~\le~\mathbb E\big[R_{ui}(0)\big]~\le~\frac{K_3}{\alpha_{ui}}~.
\]
Hence $M_{ui}$ is bounded in $L^2$ and converges almost surely. By
lemma~\ref{LEM:delayed-credits}, $I_{ui}(t)$ converges as well.

\emph{Requests follow the clock.} By~\eqref{EQ:harmonic},
$H_{ui}(t)-\tau_u(t)=M_{ui}(t)-I_{ui}(t)$ converges almost surely, hence remains bounded,
and so does $\log e_{ui}(t)-\tau_u(t)$ by the bounds on $H_{ui}$. That is, there are random
constants $0<a'<b'<\infty$ such that
\begin{equation}
  \label{EQ:selection-clock}
  a'\,e^{\tau_u(t)}~\le~e_{ui}(t)~\le~b'\,e^{\tau_u(t)}
  \qquad\text{for all }t~.
\end{equation}

\emph{Completed counts.} Work on $\{\zeta=\infty\}$. For a large time $t$, let $W_t$ be the
set of expansions of type $u$ during the last unit of clock time, that is, the times
$s<t$ such that $u_s=u$ and $\tau_u(t)-1\le\tau_u(s)<\tau_u(t)$. Weighted by the clock
increments, the average pending fraction over $W_t$ is
\[
   \bar\pi_t~=~\frac{\sum_{s\in W_t}w_s\,D_{ui}(s)/e_{ui}(s)}{\sum_{s\in W_t}w_s}~.
\]
The numerator is part of the tail of the convergent series $I_{ui}$, so it tends to zero.
The denominator tends to one, because it lies between $1-\max_{s\in W_t}w_s$ and $1$, and
the clock increments tend to zero. Hence $\bar\pi_t\to0$. For large $t$, $\bar\pi_t<\frac12$,
so that some $s\in W_t$ has a pending fraction $D_{ui}(s)/e_{ui}(s)\le\frac12$. Since
$D_{ui}=e_{ui}-d_{ui}$, this means $d_{ui}(s)\ge\frac12e_{ui}(s)$. Over this unit of clock time, $e_{ui}$ grows by
at most the factor $1/\rho=e\,b'/a'$, by~\eqref{EQ:selection-clock}. Since $d_{ui}$ is
non-decreasing, for all large $t$,
\[
   d_{ui}(t)~\ge~d_{ui}(s)~\ge~\tfrac12\,e_{ui}(s)~\ge~\tfrac12\rho\,e_{ui}(t)~.
\]

\emph{All productions.} By~\eqref{EQ:selection-clock}, all the selection counts
$e_{ui}$ of the productions of type $u$ are comparable to $e^{\tau_u(t)}$, hence to their
sum $e_u(t)$. By the previous paragraph, the completed counts are eventually comparable as
well, and so are the $c_{ui}=d_{ui}-\alpha_{ui}$, which tend to infinity. If $A_{vui}>0$,
then $e_v(t)\ge c_v(t)\ge c_{ui}(t)$, which is eventually at least a positive fraction of
$e_u(t)$. Since the grammar is irreducible, all the $e_u(t)$ are eventually comparable to
each other, hence to their sum $\sum_ue_u(t)=t+\|\boldsymbol\alpha\|_1$. Combining these
comparisons gives the theorem.
\end{proof}

\subsection{Halting}
\label{SEC:endgame-halting}

The final argument compares two facts about the spine. On the one hand, the conditional
probability of halting given the past must tend to zero on a trajectory that does not
halt, which forces the spine to grow faster than $\sqrt t$. On the other hand, the average
length of the spine grows like $\sqrt t$.

\medskip
\begin{theorem}
\label{THM:halting-irreducible}
For every irreducible grammar and every choice of smoothing coefficients, the {\Polya}
grammar halts with probability one.
\end{theorem}
\begin{proof}
Fix $c>0$, and call a time $s\ge1$ \emph{regular} when $s<\zeta$ and
$c_{ui}(s)\ge c\,s$ for every production. Let $S_c$ be the event that $\zeta=\infty$
and that all times are eventually regular,
\[
   S_c~=~\{\zeta=\infty\}\;\cap\;\bigcup_{t_0\ge1}\;\bigcap_{s\ge t_0}\{s\text{ is regular}\}~.
\]
By theorem~\ref{THM:linear-growth}, the event $\{\zeta=\infty\}$ is, up to a null set, the
countable union of the events $S_c$ over $c=1/n$. It is therefore enough to show that
$P(S_c)=0$.

\emph{Completion from a regular state.} Let $t$ be a regular time with
$\sqrt{c\,t}\ge2K_2$, and let $\ell_1,\dots,\ell_z$ be the non-terminal leaves of
$\T_t$ from left to right, with $z\le1+m_{\max}A_t$, where $A_t$ is the number of spine
nodes at time $t$. Let $\sigma_1=t$, and for $j\ge2$ let
$\sigma_j$ be the first time at which $\ell_j$ is the leftmost non-terminal leaf, with
$\sigma_j=\infty$ if there is none. Leaf $\ell_j$ becomes the leftmost non-terminal leaf
exactly when the subtree of $\ell_{j-1}$ completes, and the process halts when the subtree
of $\ell_z$ completes. By corollary~\ref{COR:explorations}
applied at the stopping times $\sigma_j$, and since $c_\star(\sigma_j)\ge c_\star(t)\ge ct$,
each of these subtrees fails to complete with conditional probability at most
$K_2/\sqrt{ct}$. Conditioning successively, and using $\log(1-y)\ge-2y$ for
$0\le y\le\frac12$,
\begin{equation}
  \label{EQ:frontier}
  Q_t~:=~P\big(\zeta<\infty\,\big|\,\mathcal F_t\big)
  ~\ge~\Big(1-\frac{K_2}{\sqrt{ct}}\Big)^{z}
  ~\ge~\exp\Big(-\frac{2K_2\,(1+m_{\max}A_t)}{\sqrt{ct}}\Big)~.
\end{equation}

\emph{The spine must grow fast.} By L\'evy's zero-one law, $Q_t$ converges almost surely
to the indicator of $\{\zeta<\infty\}$. On $S_c$, it therefore tends to zero, while all large
times are regular, so that~\eqref{EQ:frontier} holds for all large $t$. Hence, almost
surely on $S_c$,
\begin{equation}
  \label{EQ:spine-fast}
  \frac{A_t}{\sqrt t}~\longrightarrow~\infty~.
\end{equation}

\emph{The spine is short on average.} We can only control the spine nodes expanded at
regular times, at which~\eqref{EQ:exploration-bounds} gives the rate $K_2/\sqrt{c\,s}$.
Let $A^{\mathrm{reg}}_t\le A_t$ count the spine nodes at time $t$ that were expanded at regular
times. Let $T\ge1$, and consider a node $x$ expanded at a regular time $s<T$. 
Let $N_s$ be the number of selections in its subtree until it
completes, including its own, with $N_s=\infty$ if it never completes.
Let $L_s$ be the cost of this exploration, and $U_s=\min(L_s,1)$ its truncation. 
Since $d_{ui}(s)\le s+\|\boldsymbol\alpha\|_1\le T+\|\boldsymbol\alpha\|_1$ for every
production, $L_s\ge N_s/(T+\|\boldsymbol\alpha\|_1)$, and, therefore, 
$\min(N_s,T)\le(T+\|\boldsymbol\alpha\|_1)\,U_s$. Since all selections
happen in the subtree of $x$ until it completes, the node $x$ is in the spine during at
most $\min(N_s,T)$ of the times $t\le T$. By~\eqref{EQ:exploration-bounds}, since regularity is
known at time $s$,
\begin{equation}
  \label{EQ:average-spine}
  \mathbb E\Big[\sum_{t\le T}A^{\mathrm{reg}}_t\Big]
  ~\le~(T+\|\boldsymbol\alpha\|_1)\sum_{s<T}\frac{K_2}{\sqrt{c\,s}}
  ~\le~K_c\,T^{3/2}~,
\end{equation}
where $K_c$ depends on $c$, the grammar and $\boldsymbol\alpha$. By Fatou's lemma,
\[
   \mathbb E\Big[\liminf_{T\to\infty}\;T^{-3/2}\sum_{t\le T}A^{\mathrm{reg}}_t\Big]
   ~\le~ \liminf_{T\to\infty}\:\mathbb E\Big[T^{-3/2}\sum_{t\le T}A^{\mathrm{reg}}_t\Big]
   ~\le~K_c~,
\]
so that the lower limit $\liminf_{T\to\infty}\;T^{-3/2}\sum_{t\le T}A^{\mathrm{reg}}_t$
is finite almost surely.

\emph{Conclusion.} On $S_c$, let $t_0$ be a time from which all times are regular. The
spine nodes at time $t$ that were expanded before time $t_0$ are at most $t_0$, so that
$A^{\mathrm{reg}}_t\ge A_t-t_0$. By~\eqref{EQ:spine-fast},
for every $M>0$, almost surely on $S_c$, $A^{\mathrm{reg}}_t\ge M\sqrt t$ for all large $t$,
hence $\liminf_TT^{-3/2}\sum_{t\le T}A^{\mathrm{reg}}_t\ge\frac23M$. Since $M$ is arbitrary,
this lower limit is infinite almost surely on $S_c$. Therefore $P(S_c)=0$.
\end{proof}

\paragraph{Remarks.}
\begin{itemize}
  \item[(i)]
The two estimates of theorem~\ref{THM:subtree} play different roles. The uniform chance
$\delta_G$ of completing with bounded cost drives the growth in clock time
(lemma~\ref{LEM:clock-growth}) from any state, however small some production
probabilities may be. The rate $c_\star^{-1/2}$ makes the delayed credits summable
(lemma~\ref{LEM:delayed-credits}) and absorbs the spine whose
average length grows like $\sqrt t$ while $c_\star$ grows like~$t$.
  \item[(ii)]
Linear growth means that the production probabilities remain bounded away from zero. No
production can lose its probability, and in particular no singular regime can form.
The urn identity~\eqref{EQ:harmonic} is where this happens. Without delays,
$I_{ui}=0$, and~\eqref{EQ:harmonic} is the usual {\Polya} urn property that all colors
grow at the same exponential rate in the clock. The delays only subtract a summable
amount.
  \item[(iii)]
The final argument uses the conditional probability of halting $Q_t$, that is, the
prediction of the process about its own future. L\'evy's zero-one law, the simplest
instance of the merging results of \citet{blackwell-dubins-1962}, says that this
prediction becomes certain. Any lower bound on $Q_t$ in terms of the current state thus
turns into a constraint that the state must violate on non-halting trajectories. For
instance, the first inequality of theorem~\ref{THM:subtree} alone gives
$Q_t\ge\delta_G^{\,z}$, where $z$ is the number of non-terminal leaves of $\T_t$, so
that this number tends to infinity on non-halting trajectories. The rate
of~\eqref{EQ:exploration-bounds} sharpens this into~\eqref{EQ:spine-fast}.
\end{itemize}

% ==============================
% More

\section{Numerical illustration}
\label{SEC:numerics}

This section illustrates the mechanisms of the proof on two small grammars,
\[
    S\to S\,a\mid T\,T \qquad
    T\to S\mid b
\]
and
\[
    S\to U\,a\mid T\,T \qquad
    U\to S\,a\mid T\,T \qquad
    T\to S\mid b ~.
\]
Both grammars are irreducible, so that theorem~\ref{THM:halting} applies through
section~\ref{SEC:endgame} without the reduction of section~\ref{SEC:reduction}. They were
chosen because they look like good candidates for a singular regime. The type $S$ in the
first grammar, and the cycle $\{S,U\}$ in the second, can only leave their loop through the
productions $\cdot\to T\,T$. We moreover give the loop productions a large smoothing
coefficient, so that the process starts with a large loop/exit ratio.

Let $\tau=p(T\to S)$, and let $e=p(S\to T\,T)$ and $f=p(U\to T\,T)$ be the exit
probabilities. The mean matrix $\mathbf B$ of the PCFG with these probabilities satisfies
\[
   \det(\mathbf I-\mathbf B)=\left\{\begin{array}{ll}
      e\,(1-2\tau) & \text{for the first grammar,} \\
      \big(1-(1-e)(1-f)\big)\,(1-2\tau) & \text{for the second grammar.}
    \end{array}\right.
\]
A long derivation drives the probabilities $\mathbf p(\mathbf d(t))$ towards criticality.
This can happen in two ways: either the exit probabilities tend to zero, which would be a
singular regime, or $\tau$ tends to $1/2$. The simulations below show the latter, consistent with~theorem~\ref{THM:linear-growth}.

\paragraph{Methods.}
The {\Polya} grammar usually halts quickly, so that plain sampling never reaches the
regime of long derivations. The experiments therefore rely on \emph{fixed-effort
multilevel splitting}. A population of $N$ instances of the process is advanced to time
$t_k$. Halted instances are discarded and replaced by copies of randomly selected surviving
instances. The $N$ resulting instances are then advanced to time $t_{k+1}=2t_k$, each with
an independent random stream, and so on. The simulations use $N=128$ instances, $t_0=256$,
and smoothing coefficients $\alpha=10$, except $\alpha=200$ for the loop productions
$S\to S\,a$, $S\to U\,a$ and $U\to S\,a$.

\begin{figure}[p]
\centering
  Grammar: $ S\to S\,a\mid T\,T~, \quad T\to S\mid b $.\\
  \includegraphics[width=.98\linewidth]{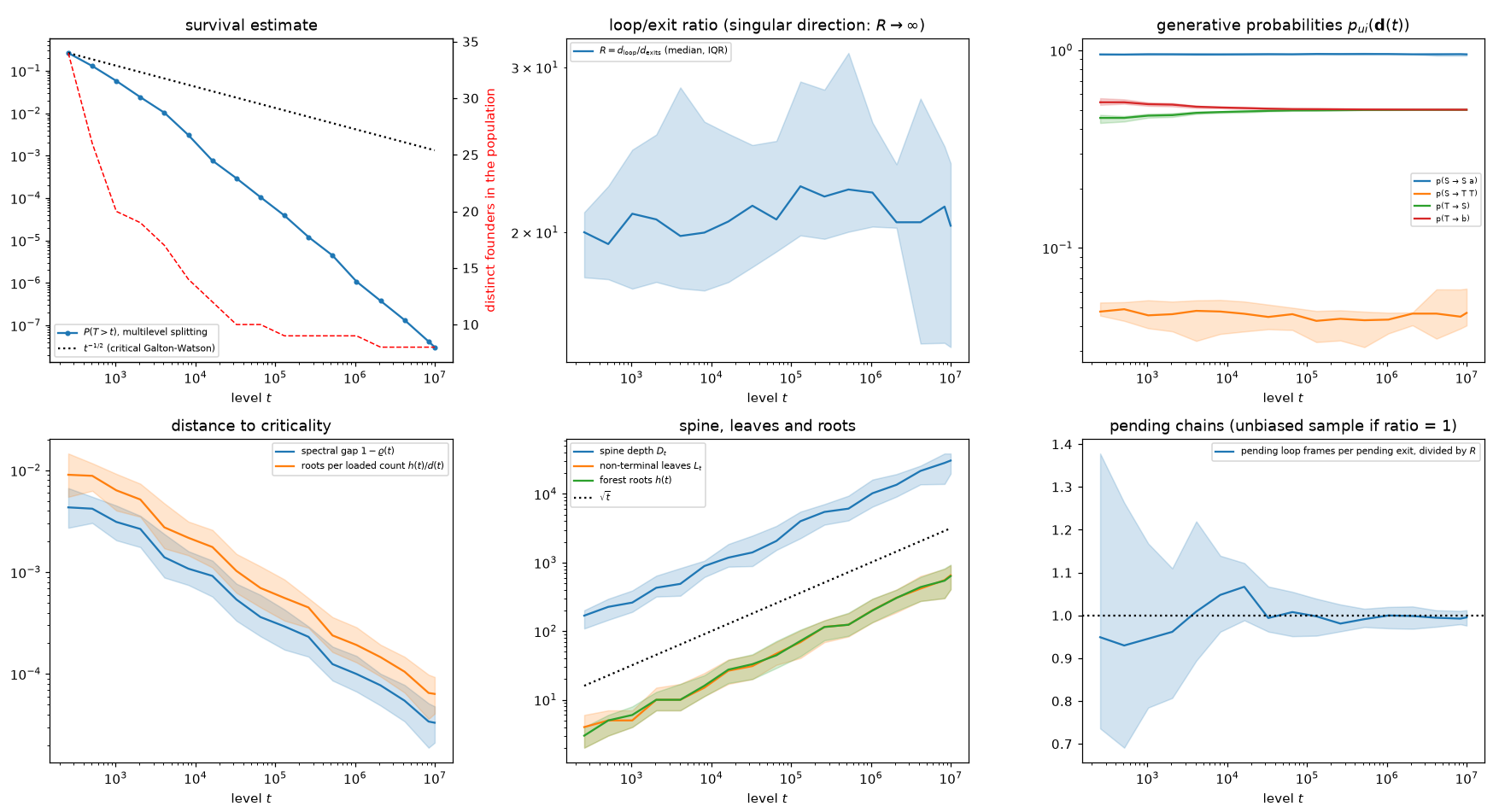}\\[1ex]
  Grammar: $ S\to U\,a\mid T\,T~, \quad U\to S\,a\mid T\,T~, \quad T\to S\mid b $.\\
  \includegraphics[width=.98\linewidth]{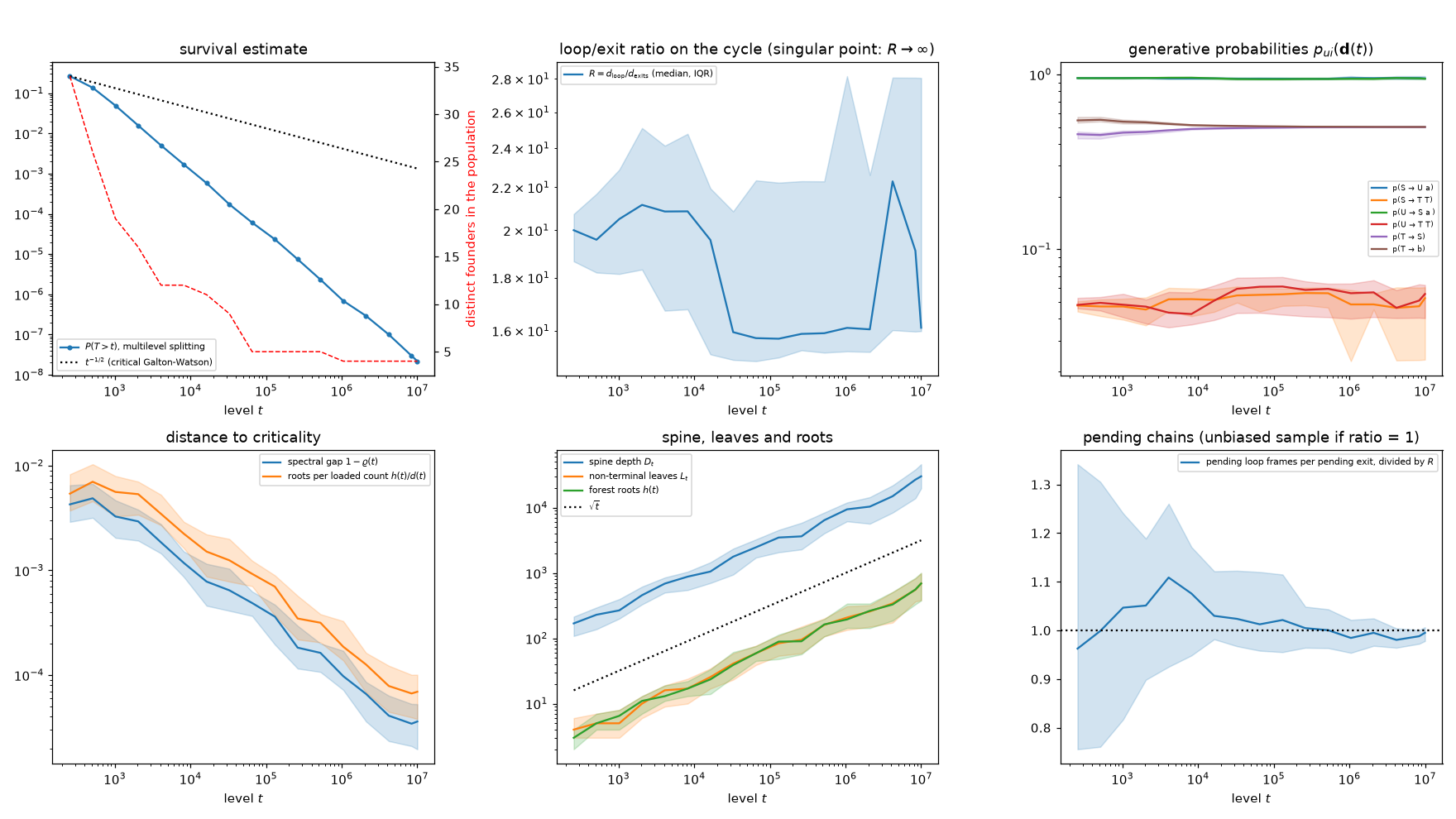}
    \caption{\label{FIG:numerics} \small
Multilevel splitting for the two grammars of section~\ref{SEC:numerics}, with $N=128$
instances, $\alpha=10$, and $\alpha=200$ for the loop productions. Curves show medians
and quartiles over the instances that survive up to level~$t$. The panels are
discussed in the main text.}
\end{figure}

\paragraph{Observations.}
Figure~\ref{FIG:numerics} reports survival estimates, and medians and quartiles over the
instances that survive up to level $t$. The observations match the steps of the proof.
\begin{itemize*}
\item \emph{Halting (panel 1).}
    The estimated survival probability $P(\zeta>t)$ decreases much faster than the tail
    $t^{-1/2}$ of a critical Galton--Watson tree. Our theory gives no rate for this
    probability. The dashed red curve counts the distinct founders of the surviving
    population, whose decrease reflects the genealogical collapse inherent to splitting and may affect the observed rate in 
    unknowm ways.
\item \emph{No production loses its probability (panels 2 and 3).}
    The production probabilities $p_{ui}(\mathbf d(t))$ remain bounded away from zero, and
    the loop/exit ratio $R=d_{\mathrm{loop}}/d_{\mathrm{exit}}$ wanders and then
    stabilizes, as predicted by theorem~\ref{THM:linear-growth}. Its late fluctuations
    reflect the small number of distinct founders. Criticality is reached
    through $p(T\to S)\to1/2$, while the exit probabilities freeze at random positive
    values.
\item \emph{Distance to criticality (panel 4).}
    The spectral gap $1-\varrho(t)$, where $\varrho(t)$ is the spectral radius of the
    matrix $\mathbf B$ of section~\ref{SEC.definitions} for the probabilities
    $\mathbf p(\mathbf d(t))$, decreases like
    the number of forest roots per loaded count $h(t)/d(t)$, as suggested by the forest
    identity of lemma~\ref{LEM:forest-identity}. Both decrease like $t^{-1/2}$, consistent with the theory.
\item \emph{Square-root scaling (panel 5).}
    On surviving trajectories, the spine depth $D_t$, the number of non-terminal leaves,
    and the number of forest roots $h(t)$ all grow like $\sqrt t$. This is the scaling of
    the final argument of section~\ref{SEC:endgame-halting}. The spine is of order
    $\sqrt t$, as in~\eqref{EQ:average-spine}, while each exploration fails with
    probability of order $c_\star^{-1/2}$, that is, $t^{-1/2}$. Their product remains of
    order one, so that the argument is tight: a non-halting trajectory would need a spine
    growing faster than $\sqrt t$, as in~\eqref{EQ:spine-fast}.
\item \emph{Delays (panel 6).}
    The time-averaged number of pending loop selections per pending exit selection,
    divided by $R$, tends to one. The selections awaiting completion are therefore a
    representative sample of all selections, and the delays do not bias the counts, in
    agreement with the urn identity~\eqref{EQ:harmonic}, in which the delays only subtract
    a summable amount.
\end{itemize*}
These simulations condition on survival up to level $t$, whereas the bounds of the proof
concern unconditional expectations. They nevertheless show the regime described by the
proof: the production counts grow linearly, the frozen PCFG approaches criticality at the
rate $t^{-1/2}$, and the spine grows like $\sqrt t$.

\section{AI and the proof}
\label{SEC:ai}

We started working on this problem months before the appearance of AI systems able to reliably carry out this flavor of mathematics. We were initially frustrated by AI systems hand-waving the tricky parts without realizing how wrong they could be.  Starting mid 2026, they turned into reliable partners, able to explore all kinds of hypotheses, to work out the time-consuming details with great speed, and to proofread without tiring. 

\emph{We carry out this research because we seek to understand certain phenomena, and we write this paper to share this understanding with others, possibly humans.}

In order to achieve this goal, we first avoided using AI for extensive combinatorial searches of the plausible proof space. We instead relied on humans reading the evolving argument and returning the next day with ideas effortlessly produced in their sleep that AI systems can then efficiently explore and criticize. 
AI systems used in this manner were noticeably more effective at developing arguments that resemble
those found in the literature (branching processes, Lyapunov methods).
This strategy gave us a partial proof of the theorem under the assumption $\liminf p_{ui}(t)>0$,
as well as a path to weaken this assumption to the absence of singular regime.

In the end, Y.V. ran a more aggressive AI-driven search, obtained a complete proof, and reduced its lengthy original text to a sometimes elliptic ten-page note. Thanks to several months working on this problem, we were able to provide a complete exposition and to discuss why these sometimes complex moves are necessary. AI systems were also very useful to refine the text into its current state. In this phase, L.B. judged the readability of the text by a reasonably informed reader, flagging gaps or notational clashes, and pointing out potential ways to simplify the argument.
The AI systems checked the arguments line by line, proposed and carried out fixes, and discussed the pros and cons of alternative formulations. This division of labor reflects what we believe a paper proving a theorem must now be. When AI systems can produce and verify proofs, a proof alone conveys little understanding. A paper must also explain its proof moves far more extensively than papers used to: why each step is needed, what would fail without it, and where the argument has no slack.  

The particular problem makes an interesting case study because {\Polya} grammars predict any consistent PCFG, potentially running in the critical regime or arbitrarily close to the singular regime. This means that there is very little slack in the proof. For instance, section~\ref{SEC:endgame} first establishes a coarse but tricky result (lemma~\ref{LEM:clock-growth}) then refines it into the much stronger result (theorem~\ref{THM:linear-growth}) that is needed to conclude.

A recurring pattern in the final proof suggests that a more elegant argument may be
lurking. Three times, an estimate that holds conditionally on the current state, with a
fixed probability or in expectation, is upgraded into an almost sure conclusion by a
zero-one type result. The growth in clock time (lemma~\ref{LEM:clock-growth}) uses the
uniform chance $\delta_G$ of theorem~\ref{THM:subtree} in each block of clock time, and
concludes with the Borel--Cantelli lemma. The convergence of the urn identity
(theorem~\ref{THM:linear-growth}) rests on a martingale that is bounded in $L^2$, but also
bounded above with bounded increments, so that it must converge, since such a martingale
either converges or oscillates between $-\infty$ and $+\infty$
(proposition~\ref{PROP:urn-delays}). Finally,
the halting argument (theorem~\ref{THM:halting-irreducible}) uses L\'evy's zero-one law: the
conditional probability of halting tends to zero on trajectories that do not halt, which
the rate $K_2/\sqrt{c_\star}$ of theorem~\ref{THM:subtree} translates into a constraint on
the spine. Each use applies the same conditional estimates at a different scale: a block of
clock time, the whole history of a production, and the current frontier. It is tempting to
believe that a single statement, perhaps a well-chosen supermartingale or a conditional
zero-one lemma applied once to the right quantity, could replace the three of them, and
with them much of the machinery of clocks and blocks. Neither we nor the AI systems we
worked with have found it.

Although the complete proof comes from AI systems, the {\Polya} grammar construction,
the halting question, and the uses of {\Polya} grammars outlined in section~\ref{SEC:discussion}
are entirely human contributions. It seems that in the age of AI, the price of a proof has gone down,
and the price of asking the right question has gone up.

\section*{Acknowledgment}
\acks

\bibliographystyle{tmlr}
\bibliography{stories}

% ===============================
\newpage
\appendix
% ============================================================
\section{{\Polya} urns with delayed credits and grammars with lags}
\label{SEC:app-lag}
% ============================================================

The proof of section~\ref{SEC:endgame} reduces the {\Polya} grammar to a {\Polya} urn whose
draws are credited with a delay. This appendix isolates this building block, and extends
theorem~\ref{THM:halting} to {\Polya} grammars whose probabilities are computed from counts
that lag behind by a bounded number of steps. Urns whose draws influence the composition
only after a random delay have been studied as models of adaptive clinical trials with
delayed responses \citep{bai-hu-rosenberger-2002,hu-zhang-2004}, under distributional
assumptions on the delays. The criterion below is pathwise. We give the key arguments in enough detail to
rewrite complete proofs along the lines of the main text.

\subsection{{\Polya} urns with delayed credits}

Consider an urn with a finite set of colors $i$ and smoothing coefficients $\alpha_i>0$. The
urn is drawn at times that are known when they occur, and each draw is \textbf{credited}
at some later time, possibly never, by an arbitrary mechanism adapted to the history. At a
time $s$, let $e_i(s)$ be $\alpha_i$ plus the number of earlier draws of color $i$, let
$d_i(s)\le e_i(s)$ be $\alpha_i$ plus the number of these draws that have been credited,
and let $D_i(s)=e_i(s)-d_i(s)$ count the pending ones. Write $e=\sum_ie_i$ and
$d=\sum_id_i$. At a draw, color $i$ is drawn with probability $d_i(s)/d(s)$. Define the
clock and the delayed credits
\[
   \tau(t)~=~\sum_{s<t}w_s~,\qquad w_s~=~\frac1{d(s)}~,
   \qquad\qquad
   I_i~=~\sum_sw_s\,\frac{D_i(s)}{e_i(s)}~,
\]
where the sums range over the times at which the urn is drawn.

\medskip
\begin{proposition}[Urns with delayed credits]
\label{PROP:urn-delays}
For every color $i$, almost surely on the event $\{I_i<\infty\}$, the difference
$\log e_i(t)-\tau(t)$ converges to a finite limit. In particular, almost surely on the
event that all the $I_i$ are finite, the ratios $e_i(t)/e_j(t)$ converge to positive
finite limits, and every color keeps a positive proportion of the draws.
\end{proposition}
\begin{proof}
With the harmonic sum $H_i$ of the proof of theorem~\ref{THM:linear-growth}, which is within
$1/\alpha_i$ of $\log(e_i/\alpha_i)$, the same computation gives the urn identity
$H_i(t)=\tau(t)-I_i(t)+M_i(t)$, where $I_i(t)$ is the part of $I_i$ before time $t$ and
$M_i$ is a martingale with increments bounded by $1/\alpha_i$. The computation of
lemma~\ref{LEM:clock}, with $e\ge d$, gives $e(t)\le\big(\sum_j\alpha_j\big)e^{\tau(t)}$.
Hence $M_i=H_i-\tau+I_i\le\log\big(\sum_j\alpha_j/\alpha_i\big)+1/\alpha_i+I_i$ is bounded
above on $\{I_i<\infty\}$. A martingale with bounded increments either converges to a
finite limit or has $\limsup=+\infty$ and $\liminf=-\infty$, almost surely
\citep[Thm.~4.3.1]{durrett-2019}. Hence $M_i$ converges, and so does $\log e_i-\tau$.
\end{proof}

When moreover $d\to\infty$, the argument of the paragraph \emph{Completed counts} in the
proof of theorem~\ref{THM:linear-growth} shows that $d_i\ge c\,e_i$ eventually, for some
random $c>0$. The same martingale argument can replace the bound in $L^2$ used in that
proof.

\paragraph{Lagging urns.}
We call \textbf{lagging {\Polya} urn} an urn with delayed credits in which each draw is
credited at most $\delta$ draws later, times being counted in draws, so that the counts in
use lag behind the draws by at most $\delta$ draws. Then $d_i(s)\ge e_i(s-\delta)$ and $D_i(s)\le e_i(s)-e_i(s-\delta)$, with
$e_i(s)=\alpha_i$ for $s\le0$. Since $w_s\le1/d_i(s)$,
\[
   w_s\,\frac{D_i(s)}{e_i(s)}~\le~\frac{e_i(s)-e_i(s-\delta)}{e_i(s-\delta)\,e_i(s)}
   ~=~\frac1{e_i(s-\delta)}-\frac1{e_i(s)}~,
\]
and these terms telescope: since $1/e_i$ is non-increasing and equal to $1/\alpha_i$ for
$s\le0$, their sum is at most $\delta/\alpha_i$. Hence $I_i\le\delta/\alpha_i$
deterministically, and proposition~\ref{PROP:urn-delays} applies to every lagging urn. Each draw remains pending
during at most $\delta$ draws, during which it weighs about $1/(d\,e_i)$, so that the delayed
credits behave like $\sum1/k^2$ rather than $\sum1/k$.

\paragraph{{\Polya} grammars.}
In the {\Polya} grammar, each type $u$ is an urn on its productions, drawn at the expansions
of type $u$, and a selection is credited when its node completes. This is an urn with
delayed credits, but not a lagging urn: a node can take arbitrarily many steps to complete,
or never complete on a trajectory that does not halt. These delays are instead short in
clock time. The clock duration of a pending selection is at most the cost of its exploration (lemma~\ref{LEM:clock}), whose
expectation is $O(c_\star^{-1/2})$ (theorem~\ref{THM:subtree}), and $c_\star$ grows
exponentially in clock time (lemma~\ref{LEM:propagation}). This is why the delayed credits
are finite (lemma~\ref{LEM:delayed-credits}).

\subsection{{\Polya} grammars with lagged counts}

The {\Polya} grammar already credits its selections with a delay, when their nodes
complete, and these delays are not bounded. We now add a lag: the probabilities use counts
that are up to $\delta$ steps old. In the urn identity, the two effects add up. The
completion delays are controlled in clock time as in lemma~\ref{LEM:delayed-credits}, and
the lag contributes the telescoping bound of the lagging urns.

Let $\delta\ge0$ be an integer. The \textbf{{\Polya} grammar with lag bounded by $\delta$}
selects productions with the probabilities
\[
   p_{ui}(t)~=~\frac{d_{ui}(t-\delta_t)}{d_u(t-\delta_t)}~,
   \qquad\text{with}\quad \mathbf d(s)=\boldsymbol\alpha\ \ \text{for}\ s\le0~,
\]
where the lag $0\le\delta_t\le\delta$ is determined by the history up to time $t$. Since the
counts are non-decreasing, $\mathbf d(t-\delta)\le\mathbf d(t-\delta_t)\le\mathbf d(t)$. The
lag is counted in steps of the process. A single step can complete a whole chain of
ancestors, so that the number of completions hidden by the lag is not bounded.

\medskip
\begin{theorem}
\label{THM:lagged-halting}
For every irreducible grammar, every choice of smoothing coefficients, and every
$\delta\ge0$, the {\Polya} grammar with lag bounded by $\delta$ halts with probability one.
\end{theorem}

We only give state this theorem for irreducible grammars because our simple proof of theorem~\ref{THM:reduction} does not extend to that case. Writing a proof that follows the interleaving of the body and leg processes can solve the problem at the expense of bulk.

\begin{proof}[Changes to the proof]
We go through the results of the main proof in order. Constants written with a prime depend
on the grammar, on $\boldsymbol\alpha$, and on $\delta$.
\begin{itemize*}
  \item \emph{Sections~\ref{SEC:projected} and~\ref{SEC:tilted}.} Unchanged. They apply to
        the loaded counts of any finite complete forest, in particular to each $\mathbf d(s)$.
  \item \emph{Lemmas~\ref{LEM:kl-closeness}, \ref{LEM:centered-counts}
        and~\ref{LEM:entropy-inequalities}.} Unchanged. Lemma~\ref{LEM:kl-closeness} applies
        to any expansion rule, and lemma~\ref{LEM:centered-counts} to ordered forests with
        any finite number of roots.
  \item \emph{Lemma~\ref{LEM:accumulated-kl}.} Let $\sigma$ be the start of an exploration
        below a leaf $x$, let $\mathbf d=\mathbf d(\sigma)$, and measure costs with $\mathbf d$.
        As in section~\ref{SEC:closeness}, $\mathbf d(\sigma+i)=\mathbf d+\mathbf k(\omega_i)$,
        so that the $(j+1)$-th selection uses $\mathbf V_j=\mathbf d(\sigma+j-\delta_{\sigma+j})$,
        a function of $\omega_j$ and of $\mathcal F_\sigma$. The lagged rule
        $\mathbf p(\mathbf V_j)$ is compared with the hybrid reference rule that uses
        $\widehat{\mathbf p}(\mathbf V_j)$ for $j<\delta$ and $\widehat{\mathbf p}(\mathbf d)$ for
        $j\ge\delta$.
        \begin{itemize*}
          \item \emph{First phase} ($j<\delta$). Each $\mathbf V_j$ comes from a complete
                forest, and $\mathbf V_j\ge\mathbf d(\sigma-\delta)$. Each step contributes
                $\mathrm{KL}\big(\widehat{\mathbf p}(\mathbf V_j)_u\|\mathbf p(\mathbf V_j)_u\big)
                \le\max_i\log\widehat\xi_{ui}$, which is at most $\log\Xi$
                by~\eqref{EQ:tilted-bounds}, and $O\big(c_\star(\sigma-\delta)^{-1/2}\big)$ by
                lemma~\ref{LEM:f-inverse}.
          \item \emph{Second phase} ($j\ge\delta$). Here
                $\mathbf V_j=\mathbf d+\mathbf k(\omega_{j'})\ge\mathbf d$ with
                $j'=j-\delta_{\sigma+j}\ge0$, so that the denominator
                in~\eqref{EQ:per-step} is still at least $d_u\,d_{ui}$. The numerator becomes
                $\beta_{ui}-S_{ui}+\eta_{ui}$, where $S_{ui}$ is the true centered count and
                $\eta_{ui}=h_{ui}-\widehat p_{ui}h_u$, with
                $\mathbf h=\mathbf k(\omega_j)-\mathbf k(\omega_{j'})$ the completions hidden by
                the lag.
          \item \emph{The $\beta$ terms} are bounded as before, using the tree identity for
                each of the at most $k_{\max}+\delta m_{\max}$ leaves pending after the first
                phase.
          \item \emph{The $S$ terms.} The at most $\delta$ nodes of the first phase were
                drawn from other PCFGs and bias $S_{ui}$ by at most $\delta$, which contributes
                $O(\delta^2)\,\mathbb E_Q[L]$. The remaining part is bounded by
                lemma~\ref{LEM:centered-counts} as before.
          \item \emph{The $\eta$ terms.} A completion made at step $i$ is hidden at step $j$
                only if $j-\delta\le i<j$, so that each completion is hidden during at most
                $\delta$ steps. Hence $\sum_jh_{ui}(j)^2\le\max_jh_{ui}(j)\sum_jh_{ui}(j)\le
                \delta N_{ui}^2$, similarly for $h_u$, and these terms contribute
                $O(\delta)\,\mathbb E_Q[L^2]$.
          \item \emph{Reference.} The first phase makes at most $\delta$ selections, of cost
                at most $1/\max(\alpha_{\min},c_\star(\sigma))$ each, and the pending subtrees
                are independent tilted trees. The reference completes almost surely,
                and~\eqref{EQ:tilted-moment-rate} bounds the moments of its cost.
          \item \emph{Conclusion.} The accumulated relative entropy is at most $K'_1$, and
                at most $K'_1/\sqrt{\max(1,c_\star(\sigma-\delta))}$.
        \end{itemize*}
  \item \emph{Theorem~\ref{THM:subtree} and corollary~\ref{COR:explorations}.} The proof is
        unchanged, and gives the two estimates with constants $x'_G$, $\delta'_G$, $K'_2$,
        and with $c_\star(\sigma-\delta)$ in place of $c_\star(\sigma)$. For the exploration
        below the children, start from $\sigma+1$, using $\mathbf d(\sigma+1)=\mathbf d(\sigma)$.
  \item \emph{Lemma~\ref{LEM:clock}.} Use the clocks with the counts in use,
        $w'_s=1/d_u(s-\delta_s)\ge1/d_u(s)$, so that $e_u\le\alpha_ue^{\tau'_u}$ still holds.
        During an exploration started at $\sigma$, the steps $s\ge\sigma+\delta$ satisfy
        $d_u(s-\delta_s)\ge d_u(\sigma)$, so that the clock advance is at most the cost plus
        $\delta g$.
  \item \emph{Lemma~\ref{LEM:arrivals}.} For $s\ge T+\delta$, the production $(u,i)$ is
        selected with probability at least $d_{ui}(T)\,w'_s$. The lemma holds from time
        $T+\delta$, which adds at most $\delta g$ to the expected clock time.
  \item \emph{Lemma~\ref{LEM:clock-growth}.} Unchanged up to constants: $W$ and $b_0$ gain
        terms of order $\delta g$, and the proof uses $\delta'_G$ and $x'_G$. The sum
        $R_{ui}$ uses the weights $w'_s$.
  \item \emph{Lemma~\ref{LEM:propagation}.} Unchanged.
  \item \emph{Lemma~\ref{LEM:delayed-credits}.} Unchanged up to constants, since
        \[ 
           c_\star(k-\delta) \ge b\,e^{\eta\tau'_u(k-\delta)} \ge b\,e^{-\eta\delta g}e^{\eta\tau'_u(k)}~.
        \]
  \item \emph{Theorem~\ref{THM:linear-growth}.} The conditional mean of the  $H_{ui}$ increment 
        acquires an additional
        \[
           w'_t\,\frac{d_{ui}(t)-d_{ui}(t-\delta_t)}{e_{ui}(t)}
           ~\le~\frac1{d_{ui}(t-\delta_t)}-\frac1{d_{ui}(t)}
           ~\le~\frac1{d_{ui}(t-\delta)}-\frac1{d_{ui}(t)}~,
        \]
        whose sum telescopes to at most $\delta/\alpha_{ui}$. The martingale converges as in
        proposition~\ref{PROP:urn-delays}. The rest of the proof is unchanged.
  \item \emph{Theorem~\ref{THM:halting-irreducible}.} Unchanged, with
        $c_\star(\sigma_j-\delta){\ge}c\,(t-\delta)$ at stopping times $\sigma_j{\ge}t$.
        \qedhere
\end{itemize*}
\end{proof}

% ===============================

\end{document}